\documentclass[10pt,twocolumn,letterpaper]{article}

\usepackage[pagenumbers]{cvpr}

\usepackage{multirow}
\usepackage{tabularx}
\definecolor{onlinehmrblue}{RGB}{39,92,173}
\definecolor{onlinehmrgreen}{RGB}{38,140,75}

\usepackage{algorithm}
\usepackage{algpseudocode}
\algrenewcommand\algorithmicrequire{\textbf{Input:}}
\algrenewcommand\algorithmicensure{\textbf{Output:}}

\patchcmd{\abstract}{\large\bf Abstract}
  {\raisebox{-7.25pt}[\height][\depth]{\large\bf Abstract}}
  {}{\PackageWarning{footanchor}{Could not adjust the abstract heading}}

\definecolor{cvprblue}{rgb}{0.21,0.49,0.74}
\usepackage[pagebackref,breaklinks,colorlinks,allcolors=cvprblue]{hyperref}

\def\confName{CVPR}
\def\confYear{2027}

\title{FootAnchor: Gait-Grounded Metric Scale Refinement\\ for Online 3D Mesh Recovery}
\author{\textbf{Ti Wang, Xiaohang Yu, Mackenzie Weygandt Mathis} \\
École Polytechnique Fédérale de Lausanne (EPFL) \\\texttt{ \small mackenzie.mathis@epfl.ch
}
}

\begin{document}
\twocolumn[{
\maketitle
\par\noindent
\begin{minipage}{\textwidth}
    \normalfont\normalsize
    \centering
    \captionsetup{hypcap=false}
    \vspace{-25pt}
    \includegraphics[width=1.0\textwidth]{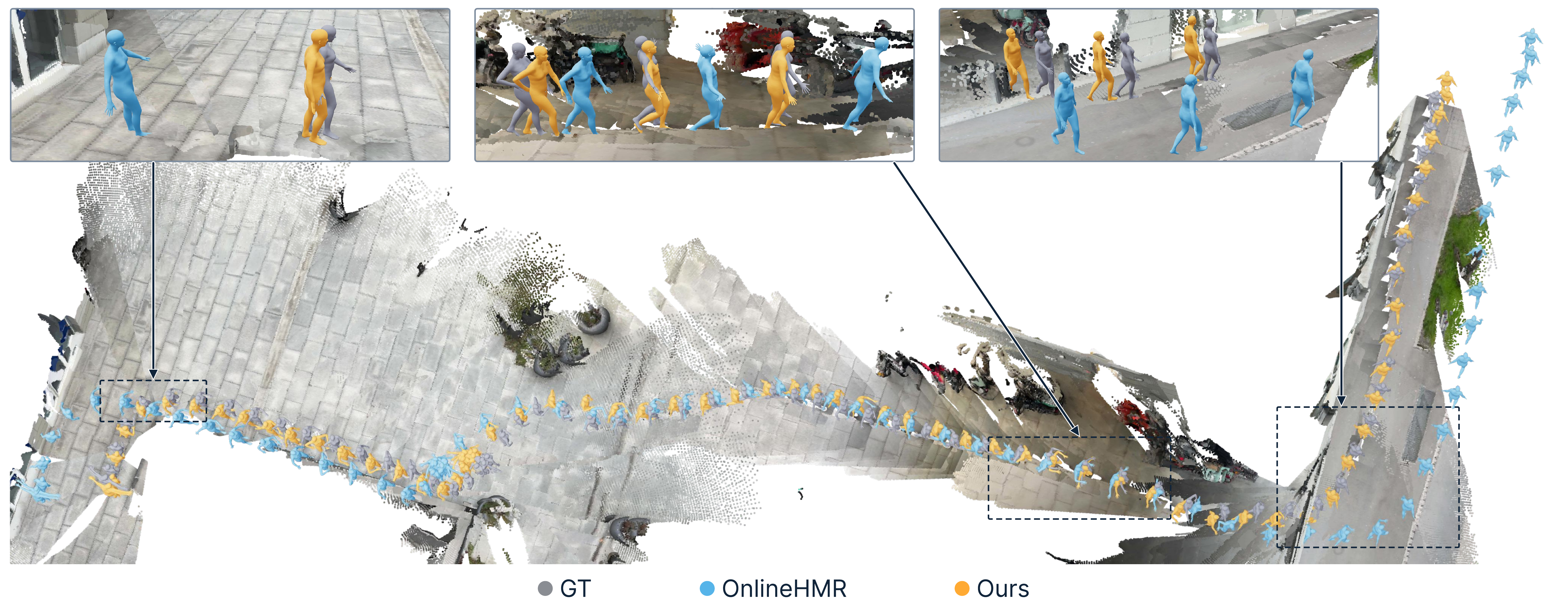}
     \vspace{-10pt}
    \captionof{figure}{
        \textbf{Online scale refinement keeps a long walk on track.}
        FootAnchor refines the depth-initialized
        scale online, keeping our reconstruction closer to GT.
        Trajectories are rigidly aligned without rescaling.
    }
    \label{fig:teaser}
\end{minipage}
\par
}]
\begin{abstract}
Online, world-grounded human mesh recovery (HMR) from monocular video needs a
metric camera trajectory, yet the online state of the art, OnlineHMR, fixes
the SLAM scale at initialization, so early errors persist. We observe that gait
provides a scale reference such that during stance, the heel and forefoot are briefly
stationary, so the foot's predicted metric motion relative to the camera must
cancel the camera's displacement. We introduce \textbf{FootAnchor}, a
training-free module that turns this constraint into closed-form scale
estimates over short causal windows and fuses them online, without rerunning
depth or revising past outputs. To provide temporally coherent body and foot geometry, we further develop \textbf{MotionAdapter}, which refines per-frame poses using pose-conditioned image features and compact recurrent part states with constant memory. On EMDB-2, FootAnchor reduces world-frame joint error by $31\%$ and trajectory error by $41\%$, with consistent gains across pipelines, cameras, and quadrupeds. Our full method outperforms OnlineHMR on 3DPW, EMDB-1, and EMDB-2.
The code is available at \href{https://github.com/AdaptiveMotorControlLab/FootAnchor}{https://github.com/AdaptiveMotorControlLab/FootAnchor}.
\end{abstract}

\vspace{-30pt}
\section{Introduction}
\label{sec:intro}

World-grounded human mesh recovery reconstructs a person's body and motion in
world coordinates from a moving camera. Recent methods combine human motion priors with camera
estimation~\cite{ye2023slahmr,tram,shen2024gvhmr}, often using future frames
or optimization over the video. We focus on the online setting, where human
and camera estimates are produced as the video arrives, as in
OnlineHMR~\cite{zhao2026onlinehmr}, Human3R~\cite{chen2025human3r}, and
UniCon3R~\cite{sur2026unicon3r}.

For pipelines that combine monocular SLAM with camera-coordinate human mesh
recovery, a key difficulty is the metric scale that
connects the two. SLAM estimates camera translation only up to scale, whereas
the human model predicts the body in metric units. OnlineHMR resolves this
mismatch by aligning metric depth with SLAM depth on the first frames and
keeps that scale fixed for the rest of the sequence. Any error in this initial scale therefore stretches or shrinks every
later camera displacement and, in turn, the recovered human trajectory, even when the body
pose is accurate (Fig.~\ref{fig:teaser}). Re-estimating scale from depth at every frame would add computation to the streaming pipeline. Yet the human mesh estimator already predicts metric body geometry in every frame. Can these predictions be used to refine the camera scale as the video
unfolds?

Human locomotion supplies a simple biomechanical prior. In walking, each foot
spends roughly 60\% of the gait cycle in stance~\cite{perry2010gait}. The heel
stays planted from initial contact until heel rise, and the forefoot from
foot-flat until toe-off. Individual foot landmarks are therefore approximately
stationary over short, recurring intervals, which pedestrian inertial
navigation exploits through zero-velocity updates~\cite{foxlin2005pedestrian}. For a stationary landmark, the change
in its metric camera-to-foot vector, expressed in world axes, cancels the
camera's metric displacement. The correct scale is the one that keeps the landmark fixed, so a planted foot
acts as a metric ruler for the moving camera, a visual zero-velocity update.

Building on this observation, we propose FootAnchor, a training-free module that refines camera translation
scale online using predicted foot motion.
FootAnchor obtains
closed-form scale estimates from predicted foot positions and SLAM camera
motion over short causal windows, without a contact detector or ground
plane. 
Because a foot is stationary only intermittently and the predictions are
noisy, it keeps only the estimates consistent with a stationary foot and
gradually fuses them into the depth-initialized scale. The updated scale is applied only to
the current camera displacement, leaving earlier outputs unchanged (Fig.~\ref{fig:teaser}). To provide temporally coherent human geometry, we introduce MotionAdapter. It retains motion history
in a separate recurrent state for each body part. It uses the current frame's
initial pose to query image features, updates these states, and predicts pose
corrections. The states have a fixed size, so MotionAdapter's temporal memory
and processing cost per frame do not grow with video length. The resulting
camera-coordinate meshes provide both the human reconstruction and the foot
landmarks used by FootAnchor.

Our method outperforms the prior state of the art, OnlineHMR, in pose accuracy
and temporal consistency. Adding FootAnchor reduces world-frame joint and trajectory errors on
EMDB-2 (Table~\ref{tab:footanchor_ablation}), including with camera
trajectories from Depth Anything 3~\cite{depthanything3} and on quadrupeds~\cite{shooter2024digidogs} (Table~\ref{tab:footanchor_animal}). The gain grows with more accurate human
geometry (world-frame joint error drops by $31.2\%$ with predicted and
$52.7\%$ with ground-truth human inputs), which motivates improving the human mesh estimator with
MotionAdapter. We summarize our contributions as:
\begin{itemize}
\item A training-free geometric method, \textbf{FootAnchor}, that
converts foot-stationarity constraints during stance into observations of
camera translation scale over short causal windows, for both human and
quadruped locomotion.
\item A recurrent residual adapter, \textbf{MotionAdapter}, that adds
temporal context to a per-frame human mesh estimator using a fixed-size
state for each body part.
\end{itemize}

\section{Related Work}
\label{sec:related}

\paragraph{Temporal modeling for human mesh recovery.}
Image-based methods estimate SMPL~\cite{loper2015smpl} parameters from
individual person crops~\cite{kanazawa2018hmr,hybrik2021Li,refit,goel2023humans}.
Clip-based methods aggregate neighboring frames through recurrent networks or
attention~\cite{kocabas2020vibe,choi2021tcmr,wan2021maed,shen2023glot,you2023pmce}.
For streaming inference, TePose~\cite{wang2022tepose} feeds previous predictions
back into the current estimate, while OnlineHMR~\cite{zhao2026onlinehmr}
maintains a cache of recent image features. Body structure also guides
part-specific image attention~\cite{kocabas2021pare} and local motion
modeling~\cite{lee2021uncertainty}. LMR~\cite{li2021lmr} represents six body
regions with separate recurrent models. CoMotion~\cite{newell2025comotion} updates person tracks through image
queries conditioned on previous poses and track states. Our MotionAdapter instead forms part queries from the current frame's
initial pose and uses separate recurrent part states to predict
residual pose corrections.

\begin{figure*}[t]
    \centering
    \includegraphics[width=\textwidth]{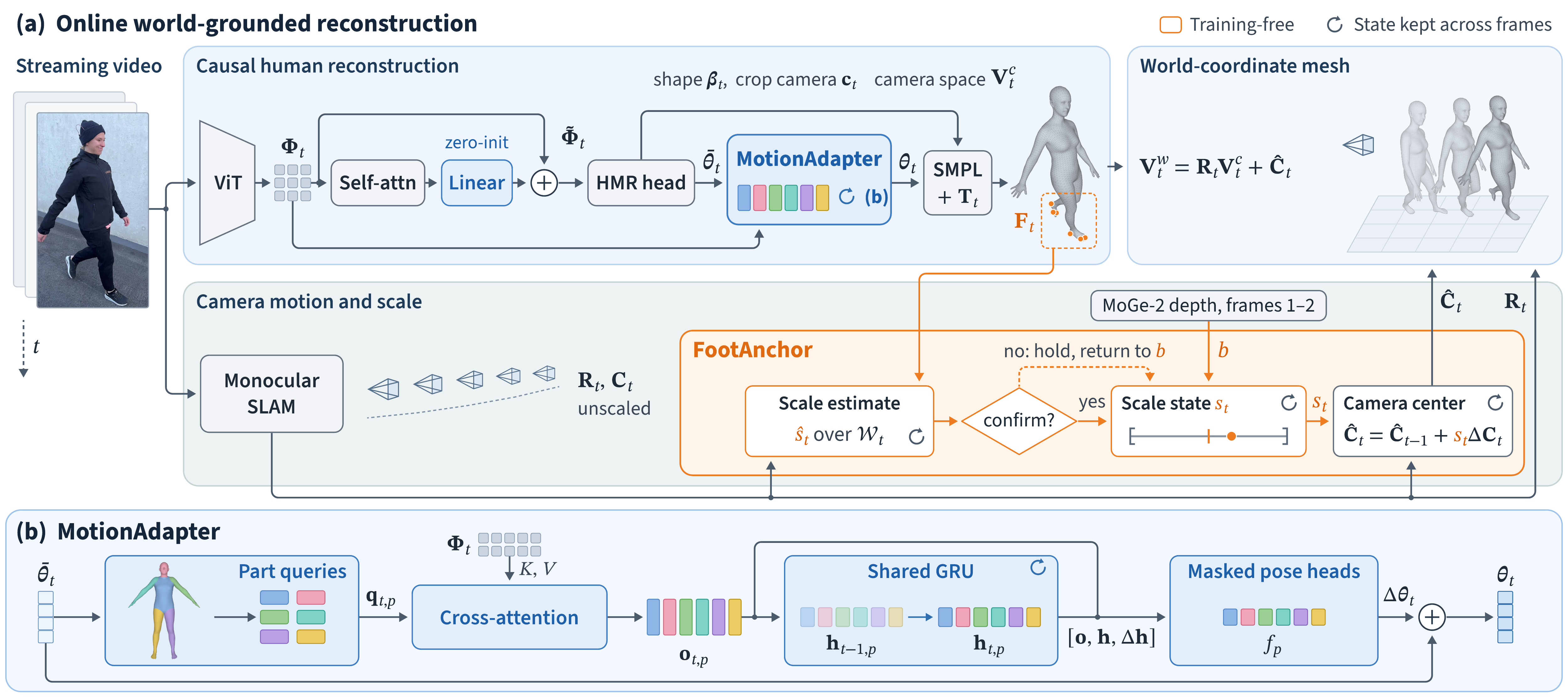}
\caption{
    \textbf{Overview of our online method.}
    (a)~In the human branch (top), a per-frame estimator predicts an initial pose
    $\bar{\boldsymbol\theta}_t$, shape $\boldsymbol\beta_t$ and crop-camera
    parameters $\mathbf c_t$. MotionAdapter refines only the pose. SMPL and the
    converted metric translation $\mathbf T_t$  yield camera-space meshes and foot landmarks
    $\mathbf F_t$. In the camera branch (bottom), monocular SLAM estimates camera rotations $\mathbf R_t$ and
    unscaled camera centers $\mathbf C_t$. FootAnchor uses foot-stationarity constraints over
    a causal window to estimate translation scale (Sec.~\ref{sec:footanchor}). Confirmed estimates update
    a bounded scale state $s_t$, initialized using metric depth from the first two frames.
    The state scales only the current camera displacement, leaving earlier outputs unchanged.
    The resulting camera poses lift the meshes into world coordinates.
    (b)~In MotionAdapter, part queries formed from $\bar{\boldsymbol\theta}_t$ attend
    to the image tokens $\boldsymbol\Phi_t$, a shared GRU updates six separate body part states, and masked heads predict a residual added
    to $\bar{\boldsymbol\theta}_t$.
}
\label{fig:overview}
\end{figure*}

\paragraph{World-grounded human reconstruction.}
Joint optimization methods recover human and camera motion together from
video~\cite{glamr,ye2023slahmr,kocabas2024pace,li2024coin}.
JOSH~\cite{liu2026joint} further incorporates scene geometry and human-scene
interaction into the optimization. TRAM~\cite{tram} and
PromptHMR~\cite{wang2025prompthmr} combine camera-coordinate HMR with SLAM and
use metric depth to resolve scale. Learned approaches regress world-frame
motion from video clips~\cite{shen2024gvhmr,hu2026watch}, while
WHAM~\cite{wham} combines motion regression with camera rotation from visual
odometry. Incremental reconstruction is explored by TRACE~\cite{trace}, which
estimates trajectories from consecutive frames, and JOSH3R~\cite{liu2026joint},
which predicts relative human transformations between adjacent frames and
composes them over time. Human3R~\cite{chen2025human3r} and
UniCon3R~\cite{sur2026unicon3r} extend CUT3R's persistent state and learned
metric reconstruction~\cite{wang2025cut3r} to joint human-scene reconstruction.
OnlineHMR~\cite{zhao2026onlinehmr} takes a modular approach, combining causal
HMR with incremental SLAM~\cite{murai2025mast3rslam} and a scale initialized
from metric depth~\cite{wang2025moge2}.

\paragraph{Human cues for camera motion and metric scale.}
Human geometry and motion provide constraints for recovering metric camera
and human trajectories~\cite{henning2022bodyslam,zhao2024synchmr,yin2024whac}.
Outside vision, foot stationarity during the stance phase of gait is a cue in pedestrian inertial navigation, where zero-velocity
updates at each footfall bound the drift of foot-mounted
sensors~\cite{foxlin2005pedestrian}. FootAnchor can be viewed as a visual
counterpart that uses footfalls to constrain SLAM translation scale.
Humans as Checkerboards~\cite{yang2025hac} relates the metric depth of predicted
contact joints to the SLAM depth in each frame and takes the median over
the whole video, yielding one scale per sequence.
HumanBA~\cite{yang2026humanba} instead decouples human motion from observed
joint trajectories to obtain pseudo-static constraints for camera bundle
adjustment. Contact and stationarity constraints also enter joint
optimization~\cite{ye2023slahmr,liu2026joint} and motion
stabilization~\cite{wham,shen2024gvhmr}. Learned methods use body-scale priors
for scene reconstruction~\cite{shi2026show} or contact representations to
refine human pose~\cite{sur2026unicon3r}.
MetricHMSR~\cite{song2026metrichmsr} learns per-pixel scale and shift
corrections for monocular scene depth, using projected human mesh depths as metric references.
FootAnchor instead estimates the SLAM translation scale causally from
short-term foot-stationarity constraints and updates it as the video
arrives, without additional training or human-to-scene correspondences.

\section{Method}
\label{sec:method}

Given a monocular video, we estimate human meshes and camera poses online in a metric world coordinate system (Fig.~\ref{fig:overview}).
The pipeline has two parallel branches. The human branch
(Fig.~\ref{fig:overview}(a), top) reconstructs camera-space meshes and uses \textbf{MotionAdapter} (Sec.~\ref{sec:hmr}) to incorporate motion history through recurrent part states.
In the camera branch (Fig.~\ref{fig:overview}(a), bottom), monocular SLAM
estimates camera rotations and unscaled translations. A metric depth model provides the initial translation scale through depth alignment.
\textbf{FootAnchor}, a training-free module, then refines this scale online using short-term stationarity constraints on the predicted foot landmarks.

\subsection{Preliminaries for Human \& Camera Geometry}
\label{sec:geometry}
We adopt SMPL~\cite{loper2015smpl} to represent the human body using pose
$\boldsymbol\theta_t\in\mathbb R^{144}$ and shape
$\boldsymbol\beta_t\in\mathbb R^{10}$. The pose contains the 6D
rotations~\cite{zhou2019continuity} of all $24$ joints, including the root
orientation relative to the current camera. A body translation
$\mathbf T_t\in\mathbb R^3$ positions the posed mesh in the camera coordinate
system. The camera-space position of vertex $k$ is therefore
\begin{equation}
\mathbf V^c_{t,k}
=\mathrm{SMPL}_k(\boldsymbol\theta_t,\boldsymbol\beta_t)+\mathbf T_t,
\label{eq:camera_mesh}
\end{equation}
where $\mathrm{SMPL}_k$ returns the posed vertex before translation.
The human branch predicts pose, shape and crop-camera parameters from the
person crop. Following TRAM~\cite{tram}, we convert the crop-camera parameters
to the metric translation $\mathbf T_t$ using the person bounding box and
camera intrinsics. Six fixed mesh vertices (the big toe, small toe and heel of
each foot) provide the camera-space foot landmarks $\mathbf F_{t,l}$ used by
FootAnchor.

Monocular SLAM provides a camera-to-world rotation $\mathbf R_t$ and an
unscaled camera center $\mathbf C_t$. Given an estimated metric camera center
$\widehat{\mathbf C}_t$, the world-space vertex is
\begin{equation}
\mathbf V^w_{t,k}=\mathbf R_t\mathbf V^c_{t,k}+\widehat{\mathbf C}_t.
\label{eq:world_mesh}
\end{equation}
We obtain $\widehat{\mathbf C}_t$ by accumulating camera displacements
using the current scale state maintained by FootAnchor
(Sec.~\ref{sec:footanchor}).

\subsection{Causal HMR with MotionAdapter}
\label{sec:hmr}

Given the current person crop $I_t$, a per-frame estimator initialized from HMR2.0b~\cite{goel2023humans} predicts an initial pose, shape and crop-camera parameters. 
To retain motion history for body regions with distinct motion patterns, \textbf{MotionAdapter} (Fig.~\ref{fig:overview}(b)) maintains a separate recurrent state for each of six body parts.
It forms part queries from the initial pose, uses the resulting image observations to update the corresponding states, and predicts a residual pose correction.

\textbf{Per-frame estimation.}
A ViT-H backbone encodes $I_t$ into $192$ patch tokens
$\boldsymbol\Phi_t\in\mathbb R^{192\times D}$, with $D=1280$.
A spatial self-attention module $f_{\mathrm{spatial}}$ processes the tokens
within the current frame, and its output is added to the backbone features
\begin{equation}
\widetilde{\boldsymbol\Phi}_t=\boldsymbol\Phi_t+
f_{\mathrm{spatial}}(\boldsymbol\Phi_t).
\label{eq:frame_tokens}
\end{equation}
The pretrained HMR2.0b head takes the resulting features as input and
predicts an initial pose $\bar{\boldsymbol\theta}_t$, shape
$\boldsymbol\beta_t$, and crop-camera parameters $\mathbf c_t$.

\textbf{Pose-conditioned part observations.}
Inspired by the part decomposition in LMR~\cite{li2021lmr} and the
pose-conditioned recurrent queries in CoMotion~\cite{newell2025comotion}, we form a query from each part's initial pose to retrieve current image
evidence before updating its recurrent state. We group the joints into
pelvis/torso, head/neck, left and right arm, and left and right leg. A binary mask
$\mathbf m_p\in\{0,1\}^{144}$ selects the rotation channels of part $p$,
with $\sum_{p=1}^{6}\mathbf m_p=\mathbf 1$. We construct the query for part $p$ as
\begin{equation}
\mathbf q_{t,p}=\mathbf e_p+
f_{\mathrm{pose}}\!\left(\mathbf m_p\odot\bar{\boldsymbol\theta}_t\right),
\qquad p=1,\ldots,6,
\label{eq:part_query}
\end{equation}
where $\mathbf e_p\in\mathbb R^d$ is a learned part embedding,
$f_{\mathrm{pose}}$ is a shared fully connected layer, and $d=128$.
The current observation of each part is obtained by cross-attending to the
original backbone features $\boldsymbol\Phi_t$, rather than the spatially
refined $\widetilde{\boldsymbol\Phi}_t$ used by the HMR head
\begin{equation}
\mathbf o_{t,p}=\mathrm{AttnBlock}(\mathbf q_{t,p},\boldsymbol\Phi_t),
\label{eq:part_observation}
\end{equation}
where $\mathrm{AttnBlock}$ applies cross-attention with normalization and
a residual connection. Each query attends to all image tokens, whereas the part
masks select pose channels only.

\textbf{Recurrent pose refinement.}
To refine the initial pose using motion history, a shared
GRU~\cite{cho2014gru} combines each part's observation with its previous
state $\mathbf h_{t-1,p}\in\mathbb R^d$
\begin{equation}
\mathbf h_{t,p}=\mathrm{GRU}(\mathbf o_{t,p},\mathbf h_{t-1,p}),
\qquad \mathbf h_{0,p}=\mathbf 0.
\label{eq:part_state}
\end{equation}
The parts share the update parameters but keep separate states. For
residual prediction, we concatenate the current observation, updated state and
state change $\Delta\mathbf h_{t,p}=\mathbf h_{t,p}-\mathbf h_{t-1,p}$
\begin{equation}
\mathbf r_{t,p}=\mathrm{LN}_{r}\!\left[
\mathbf o_{t,p};\mathbf h_{t,p};\Delta\mathbf h_{t,p}\right],
\label{eq:part_readout}
\end{equation}
where $[\cdot\,;\cdot]$ denotes concatenation and $\mathrm{LN}_{r}$ is layer
normalization. The state change exposes
how the current observation alters the part's state.
A part-specific pose head $f_p:\mathbb R^{3d}\to\mathbb R^{144}$, implemented as a fully connected layer, predicts the residual for part $p$. 
The mask $\mathbf m_p$ retains only that part's joint channels, and the masked residuals are summed and added to the initial pose
\begin{equation}
\boldsymbol\theta_t=\bar{\boldsymbol\theta}_t+\Delta\boldsymbol\theta_t,
\qquad
\Delta\boldsymbol\theta_t=\sum_{p=1}^{6}\mathbf m_p\odot f_p(\mathbf r_{t,p}).
\label{eq:part_residual}
\end{equation}
The residual heads and the output projection of the spatial self-attention module
have zero-initialized weights and biases, preserving the pretrained
prediction at initialization under the same image preprocessing.
MotionAdapter changes only the pose, and the frame's shape and crop-camera predictions pass through unchanged.
It uses only the current frame and fixed-size recurrent part states,
so its temporal memory does not grow with video length.

\subsection{Causal Scale Refinement with FootAnchor}
\label{sec:footanchor}

\begin{figure}[t]
    \centering
    \includegraphics[width=\linewidth]{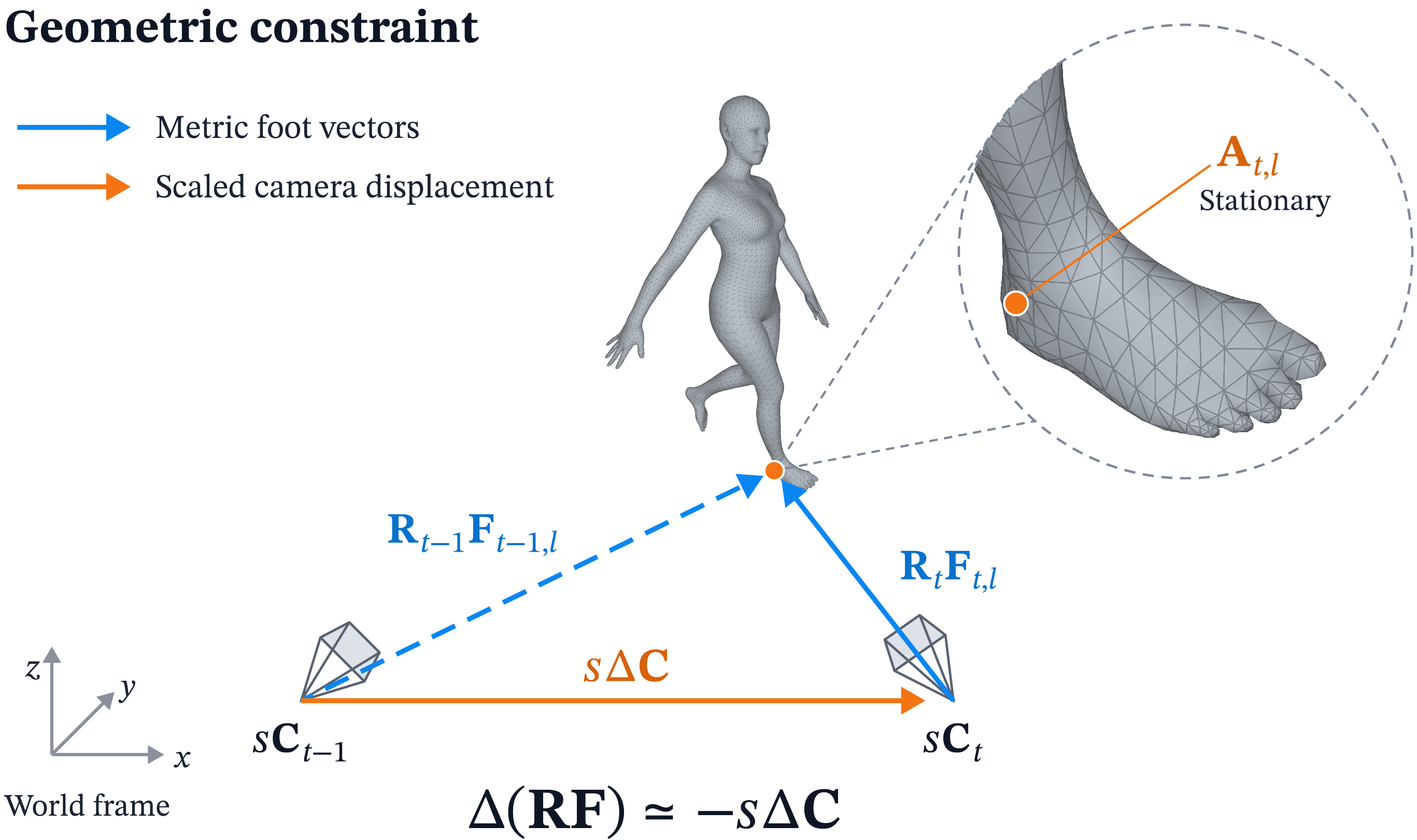}
    \caption{
        \textbf{Foot stationarity constrains camera translation scale.}
        A stationary foot landmark provides a world anchor.
        The change in its camera-relative metric vector in world
        axes (blue) cancels the scaled camera displacement (orange).
        This constrains the SLAM translation scale $s$ using
        foot geometry predicted by the human branch.
    }
    \label{fig:footanchor_geometry}
\end{figure}

During walking, each foot alternates between swing and stance. In stance, the foot rolls over the ground through successive pivots, the heel, ankle and forefoot rockers~\cite{perry2010gait}. The heel stays planted from initial contact until heel rise, and the toes stay planted from foot-flat until toe-off. Although the foot as a whole is not static, individual foot landmarks are therefore approximately stationary in world coordinates over short intervals. 
For a stationary foot landmark, the change in the metric vector from
the camera to the landmark, expressed in world axes, cancels the scaled
camera displacement (Fig.~\ref{fig:footanchor_geometry}), thereby constraining the SLAM translation scale.
Based on this cue, we propose \textbf{FootAnchor} (Fig.~\ref{fig:overview}(a), orange), which uses foot landmarks predicted by the human branch to obtain scale estimates and refine the depth-initialized scale online.
The method requires no separate contact detector, correspondences between foot landmarks and scene points,
or ground-plane estimation.

\textbf{Scale estimation from foot stationarity.}
With the notation of Sec.~\ref{sec:geometry}, a candidate scale $s$ that maps 
SLAM translation to metric units places foot landmark $l$ at the world
position
\begin{equation}
\mathbf X_{t,l}(s)=s\mathbf C_t+\mathbf R_t\mathbf F_{t,l}.
\label{eq:footanchor_world_point}
\end{equation}

Let $\mathcal W_t=\{t-N+1,\ldots,t\}$ be the causal window of the last
$N$ frames, indexed by $\tau$. We use $N=10$ frames ($0.33$\,s at
$30$\,fps), shorter than the stance phase of a typical walking
stride~\cite{perry2010gait}, so that a window can fall within a single
period of ground contact. Within this window, we fit a single
translation scale $s$. If foot landmark $l$ is stationary, we denote
its fixed world position by $\mathbf A_{t,l}$. Accounting for estimation
noise, we write
\begin{equation}
\mathbf X_{\tau,l}(s)
\simeq \mathbf A_{t,l},\qquad \tau\in\mathcal W_t.
\label{eq:footanchor_stationary}
\end{equation}

We eliminate the constant anchor $\mathbf A_{t,l}$ by subtracting the
temporal mean of Eq.~\ref{eq:footanchor_stationary} from each frame's
constraint. Let $\mathbf P_{\tau,l}=\mathbf R_\tau\mathbf F_{\tau,l}$.
We compute the temporal means of $\mathbf C_\tau$ and
$\mathbf P_{\tau,l}$ over $\mathcal W_t$ as
\begin{equation}
\bar{\mathbf C}_t=\frac{1}{N}\sum_{\tau\in\mathcal W_t}\mathbf C_\tau,
\qquad
\bar{\mathbf P}_{t,l}
=\frac{1}{N}\sum_{\tau\in\mathcal W_t}\mathbf P_{\tau,l}.
\label{eq:footanchor_temporal_means}
\end{equation}

Since $\mathbf A_{t,l}$ is constant within the window, it cancels, leaving
the centered constraint
\begin{equation}
\underbrace{\mathbf P_{\tau,l}-\bar{\mathbf P}_{t,l}}
_{\widetilde{\mathbf P}_{\tau,l}}
+s\underbrace{\left(\mathbf C_\tau-\bar{\mathbf C}_t\right)}
_{\widetilde{\mathbf C}_\tau}
\simeq\mathbf 0,\qquad \tau\in\mathcal W_t.
\label{eq:footanchor_centered}
\end{equation}

We then estimate a shared
translation scale for a candidate group of $L$ foot landmarks. We minimize
the sum of squared residuals in Eq.~\ref{eq:footanchor_centered} over the causal
window $\mathcal W_t$
\begin{equation}
\min_s\sum_{l=1}^{L}\sum_{\tau\in\mathcal W_t}
\left\|\widetilde{\mathbf P}_{\tau,l}
+s\widetilde{\mathbf C}_\tau\right\|_2^2.
\label{eq:footanchor_objective}
\end{equation}
When the camera centers vary within the window, this least-squares problem
has the closed-form solution
\begin{equation}
\hat s_t=-\frac{
\sum_{l=1}^{L}\sum_{\tau\in\mathcal W_t}
\widetilde{\mathbf C}_\tau^\top\widetilde{\mathbf P}_{\tau,l}}
{L\sum_{\tau\in\mathcal W_t}
\|\widetilde{\mathbf C}_\tau\|_2^2}.
\label{eq:footanchor_scale}
\end{equation}
Because the foot positions are predicted in metric
units, $\hat s_t$ maps SLAM translation to the same metric scale.
We retain this candidate estimate only when the window contains sufficient
camera translation and the predicted foot trajectories are consistent with
stationary positions in world coordinates.

\textbf{Scale initialization.}
Following OnlineHMR~\cite{zhao2026onlinehmr}, we use
MASt3R-SLAM~\cite{murai2025mast3rslam} to estimate camera motion.
We initialize its translation scale by aligning metric depth predicted by
MoGe-2~\cite{wang2025moge2} with unscaled SLAM depth on the first two frames.
The first frame uses its own depth-based estimate, and from the second frame
on, we use the mean of the two estimates as a fixed baseline $b$.
FootAnchor then refines this scale without further depth inference.

\textbf{Scale state and fusion.}
Since individual window estimates are noisy and valid scale observations
are not available at every frame, FootAnchor maintains a scale state
$s_t$ initialized at the depth baseline $b$.
For each foot, we evaluate Eq.~\ref{eq:footanchor_scale} for two candidate
groups, the heel alone ($L=1$) and the two toe landmarks ($L=2$). These groups
follow the sub-phases of stance: the heel anchors the foot early in stance and
the toes late in stance, after heel rise. Evaluating them separately lets a
window contribute whenever either part is planted, without requiring a flat
foot. This gives
four group estimates $\hat s_{t,g}$, $g=1,\ldots,4$, per window.
If the retained group estimates do not agree within a ratio of $1.15$ (largest over smallest), the
frame yields no combined estimate. Agreeing estimates are combined by inverse-variance weighting in log space,
$w_g\approx1/\mathrm{Var}(\log\hat s_{t,g})$.
A combined estimate is confirmed only if it is consistent with the previous
frame's estimate and the two share at least one supporting foot. We average
the two estimates in log space and clip the result to $[0.70,\,1.45]\,b$, yielding the confirmed scale observation $s^{\mathrm{obs}}_t$.
We update the scale state gradually in log space
\begin{equation}
\log s_t=(1-\alpha)\log s_{t-1}+\alpha\log s^{\mathrm{obs}}_t,
\label{eq:footanchor_fusion}
\end{equation}
where $\alpha=0.05$ controls the update rate (Sec.~\ref{sec:supp_alpha}).
This log-space smoothing corresponds to the update of a steady-state Kalman filter for a random-walk
scale, with $\alpha$ set by the process-to-measurement noise ratio. Because $s^{\mathrm{obs}}_t$ is clipped,
$s_t$ remains within the same range.
When no estimate is confirmed, the state is held, and after an extended
gap, it gradually returns toward $b$.
The detailed acceptance rules are provided in
Sec.~\ref{sec:supp_footanchor} of the supplementary material.

\textbf{Causal camera update.}
The fused scale is applied only to the current unscaled SLAM camera increment
$\Delta\mathbf C_t=\mathbf C_t-\mathbf C_{t-1}$
\begin{equation}
\widehat{\mathbf C}_t
=\widehat{\mathbf C}_{t-1}
+s_t\,\Delta\mathbf C_t.
\label{eq:footanchor_increment}
\end{equation}
Previously emitted camera positions therefore remain unchanged, and the mesh of frame $t$ is lifted to world coordinates with
Eq.~\ref{eq:world_mesh}.
We summarize the per-frame FootAnchor update in
Algorithm~\ref{alg:footanchor} of the supplementary material.

\section{Experiments}
\label{sec:experiments}

\subsection{Datasets, Metrics and Implementation Details}
\label{sec:datasets_metrics}

\textbf{Datasets.} Following prior work~\cite{tram,zhao2026onlinehmr}, we use the same
training datasets and evaluation protocols.
We train our HMR model on BEDLAM~\cite{black2023bedlam},
Human3.6M~\cite{ionescu2014human36m}, and 3DPW~\cite{vonmarcard2018recovering}.
We evaluate camera-coordinate human mesh recovery on 3DPW and
EMDB-1~\cite{kaufmann2023emdb}, and world-grounded reconstruction on
EMDB-2~\cite{kaufmann2023emdb}.
In addition, we evaluate FootAnchor on the DigiDogs animal dataset~\cite{shooter2024digidogs}.

\textbf{Evaluation metrics.} For camera-coordinate evaluation, we report pelvis-aligned mean per-joint
position error (MPJPE), Procrustes-aligned MPJPE (PA-MPJPE), and per-vertex
error (PVE), all in millimeters. We evaluate temporal consistency using
acceleration error (Accel), computed between predicted and ground-truth
joint accelerations and reported in mm/frame$^2$.
For world-coordinate joint evaluation, we follow prior
work~\cite{ye2023slahmr,wham,tram,zhao2026onlinehmr} and divide each
sequence into $100$-frame segments.
W-MPJPE$_{100}$ aligns each segment to the ground truth using the first
two valid frames, while WA-MPJPE$_{100}$ uses the entire segment.
Both metrics are reported in millimeters.
To assess long-term trajectory accuracy, we report root translation error
(RTE, in \%) over the full sequence after rigid alignment without scaling,
normalized by the total displacement.
In addition, we compute egocentric-frame root velocity error (ERVE, in mm/frame)
to measure the root motion accuracy.
Lower values indicate better performance for all metrics.

\textbf{Implementation details.} We initialize the backbone and per-frame head from
HMR2.0b~\cite{goel2023humans} and train the human branch for $60$K
iterations on a single H100 GPU. Detailed implementation and evaluation
settings are provided in Sec.~\ref{sec:implementation}.

\begin{table}[t]
    \caption{
        Comparison of camera-coordinate HMR results on 3DPW and EMDB-1.
        Mean$\pm$sample SD over three seeds for OnlineHMR$^{*}$ (our reproduction) and Ours. }
    \label{tab:onlinehmr_original_camera}
    \centering
    \normalsize
    \setlength{\tabcolsep}{1pt}
    \resizebox{\columnwidth}{!}{%
    \begin{tabular}{@{}lcccccccc@{}}
    \toprule
    \multirow{2}{*}{Models} & \multicolumn{4}{c}{3DPW} & \multicolumn{4}{c}{EMDB-1} \\
    \cmidrule(lr){2-5}\cmidrule(l){6-9}
     & PA-MPJPE $\downarrow$ & MPJPE $\downarrow$ & PVE $\downarrow$ & Accel $\downarrow$ & PA-MPJPE $\downarrow$ & MPJPE $\downarrow$ & PVE $\downarrow$ & Accel $\downarrow$ \\
    \midrule
    \multicolumn{9}{l}{\textit{Per-Frame}} \\
    HybrIK~\cite{hybrik2021Li} & 41.8 & 68.0 & 82.3 & -- & 65.6 & 103.0 & 122.2 & -- \\
    HMR2.0~\cite{goel2023humans} & 44.4 & 69.9 & 82.2 & 18.1 & 60.7 & 98.3 & 120.8 & 19.9 \\
    ReFit~\cite{refit} & 40.5 & 65.3 & 75.1 & 18.5 & 58.6 & 88.0 & 104.5 & 20.7 \\
    \midrule
    \multicolumn{9}{l}{\textit{\textcolor{onlinehmrblue}{Video-Offline}}} \\
    TCMR~\cite{choi2021tcmr} & 52.7 & 86.5 & 101.4 & 6.0 & 79.8 & 127.7 & 150.2 & 5.3 \\
    GLoT~\cite{shen2023glot} & 50.6 & 81.7 & 96.4 & 6.0 & 80.7 & 119.0 & 140.8 & 5.4 \\
    GLAMR~\cite{glamr} & 51.1 & -- & -- & 8.0 & 73.8 & 113.8 & 134.9 & 33.0 \\
    WHAM~\cite{wham} & 37.5 & 59.8 & 71.5 & 6.6 & 52.0 & 81.6 & 96.9 & 5.3 \\
    TRAM~\cite{tram} & 35.6 & 63.9 & 69.6 & \textbf{\textcolor{onlinehmrblue}{4.9}} & 45.7 & 74.4 & 86.6 & \textbf{\textcolor{onlinehmrblue}{4.9}} \\
    GVHMR~\cite{shen2024gvhmr} & 37.0 & \textbf{\textcolor{onlinehmrblue}{56.6}} & 68.7 & -- & 44.5 & 74.2 & 85.9 & -- \\
    PHMR~\cite{wang2025prompthmr} & \textbf{\textcolor{onlinehmrblue}{35.5}} & 56.9 & \textbf{\textcolor{onlinehmrblue}{67.3}} & -- & \textbf{\textcolor{onlinehmrblue}{40.1}} & \textbf{\textcolor{onlinehmrblue}{68.1}} & \textbf{\textcolor{onlinehmrblue}{79.2}} & -- \\
    \midrule
    \multicolumn{9}{l}{\textit{\textcolor{onlinehmrgreen}{Video-Online}}} \\
    TRACE~\cite{trace} & 50.9 & 79.1 & 95.4 & 28.6 & 71.5 & 110.0 & 129.6 & 25.5 \\
    Human3R~\cite{chen2025human3r} & 44.1 & 71.2 & 84.9 & -- & 48.5 & 73.9 & 86.0 & -- \\
    OnlineHMR~\cite{zhao2026onlinehmr} & 43.7 & 69.9 & 83.7 & 6.4 & 46.0 & 74.0 & 86.1 & 9.0 \\
    OnlineHMR$^{*}$~\cite{zhao2026onlinehmr} & 44.1$\pm$0.6 & 68.0$\pm$0.9 & 82.7$\pm$1.1 & 6.1$\pm$0.1 & 50.5$\pm$1.9 & 78.4$\pm$2.6 & 91.4$\pm$2.8 & 8.6$\pm$0.1 \\
    \textbf{Ours} & \textbf{\textcolor{onlinehmrgreen}{40.2}}$\pm$0.5 & \textbf{\textcolor{onlinehmrgreen}{66.7}}$\pm$0.2 & \textbf{\textcolor{onlinehmrgreen}{78.8}}$\pm$0.6 & \textbf{\textcolor{onlinehmrgreen}{5.3}}$\pm$0.1 & \textbf{\textcolor{onlinehmrgreen}{45.2}}$\pm$0.2 & \textbf{\textcolor{onlinehmrgreen}{71.3}}$\pm$0.5 & \textbf{\textcolor{onlinehmrgreen}{82.5}}$\pm$0.7 & \textbf{\textcolor{onlinehmrgreen}{7.2}}$\pm$0.1 \\
    \bottomrule
    \end{tabular}
    }
\end{table}

\begin{table}[t]
    \caption{
        Evaluation of global human motion and trajectories on EMDB-2.
        OnlineHMR$^{*}$ denotes our reproduction.
    }
    \label{tab:emdb2_global_motion}
    \centering
    \footnotesize
    \setlength{\tabcolsep}{1.5pt}
    \resizebox{\columnwidth}{!}{%
    \begin{tabular}{@{}l|ccccc@{}}
    \toprule
    Models & PA-MPJPE $\downarrow$ & WA-MPJPE$_{100}$ $\downarrow$ & W-MPJPE$_{100}$ $\downarrow$ & RTE $\downarrow$ & ERVE $\downarrow$ \\
    \midrule
    \multicolumn{6}{@{}l}{\textit{\textcolor{onlinehmrblue}{Video-Offline}}} \\
    GLAMR~\cite{glamr} & 56.0 & 280.8 & 726.6 & 11.4 & 18.0 \\
    SLAHMR~\cite{ye2023slahmr} & 61.5 & 326.9 & 776.1 & 10.2 & 19.7 \\
    WHAM (w/DPVO)~\cite{wham} & 38.2 & 135.6 & 354.8 & 6.0 & 14.7 \\
    COIN~\cite{li2024coin} & \textbf{\textcolor{onlinehmrblue}{32.7}} & 152.8 & 407.3 & 3.5 & -- \\
    TRAM~\cite{tram} & 38.1 & 76.4 & 222.4 & 1.4 & \textbf{\textcolor{onlinehmrblue}{10.3}} \\
    JOSH~\cite{liu2026joint} & -- & \textbf{\textcolor{onlinehmrblue}{68.9}} & \textbf{\textcolor{onlinehmrblue}{174.7}} & \textbf{\textcolor{onlinehmrblue}{1.3}} & -- \\
    GVHMR (w/DPVO)~\cite{shen2024gvhmr} & -- & 111.0 & 276.5 & 2.0 & -- \\
    PHMR~\cite{wang2025prompthmr} & -- & 71.0 & 216.5 & \textbf{\textcolor{onlinehmrblue}{1.3}} & -- \\
    \midrule
    \multicolumn{6}{@{}l}{\textit{\textcolor{onlinehmrgreen}{Video-Online}}} \\
    TRACE~\cite{trace} & 58.0 & 529.0 & 1702.3 & 17.7 & 370.7 \\
    JOSH3R~\cite{liu2026joint} & -- & 220.0 & 661.7 & 13.1 & -- \\
    Human3R~\cite{chen2025human3r} & -- & 112.2 & \textbf{\textcolor{onlinehmrgreen}{267.9}} & 2.2 & -- \\
    OnlineHMR~\cite{zhao2026onlinehmr} & 40.1 & 93.5 & 310.4 & 2.2 & \textbf{\textcolor{onlinehmrgreen}{12.4}} \\
    OnlineHMR$^{*}$~\cite{zhao2026onlinehmr} & 41.3 & 124.3 & 425.8 & 3.6 & 17.6 \\
    OnlineHMR$^{*}$ w/ FootAnchor & 41.3 & 110.8 & 331.8 & 2.5 & 16.5 \\
    Ours w/o FootAnchor & \textbf{\textcolor{onlinehmrgreen}{38.2}} & 107.3 & 398.0 & 3.4 & 14.3 \\
    \textbf{Ours w/ FootAnchor} & \textbf{\textcolor{onlinehmrgreen}{38.2}} & \textbf{\textcolor{onlinehmrgreen}{87.2}} & 274.0 & \textbf{\textcolor{onlinehmrgreen}{2.0}} & 12.6 \\
    \bottomrule
    \end{tabular}
    }
\end{table}

\subsection{Comparison with the State of the Art}
\label{sec:sota_comparison}

\paragraph{Camera-coordinate human mesh recovery.}
\label{sec:camera_hmr_results}
Table~\ref{tab:onlinehmr_original_camera} compares camera-coordinate
reconstruction accuracy and temporal consistency on 3DPW and EMDB-1.
Our method achieves the lowest errors across all four metrics among the
online methods compared.
The released OnlineHMR~\cite{zhao2026onlinehmr} checkpoint was selected
based on the lowest PA-MPJPE on EMDB-1. To avoid selecting checkpoints
based on evaluation-set performance, we reproduce OnlineHMR as
OnlineHMR$^{*}$ and evaluate both it and Ours using their final $60$K-step checkpoints
(Sec.~\ref{sec:supp_hmr_settings}).
Relative to OnlineHMR$^{*}$, PA-MPJPE decreases by $3.9$\,mm on
3DPW and $5.3$\,mm on EMDB-1. Acceleration error decreases by
$13.1\%$ (from $6.1$ to $5.3$) and $16.3\%$ (from $8.6$ to
$7.2$), respectively.
The improvement spans pose, mesh, and acceleration errors, indicating that
more coherent motion is recovered together with more accurate body
reconstruction. 

\begin{figure*}[t]
    \centering
    \includegraphics[width=\textwidth]{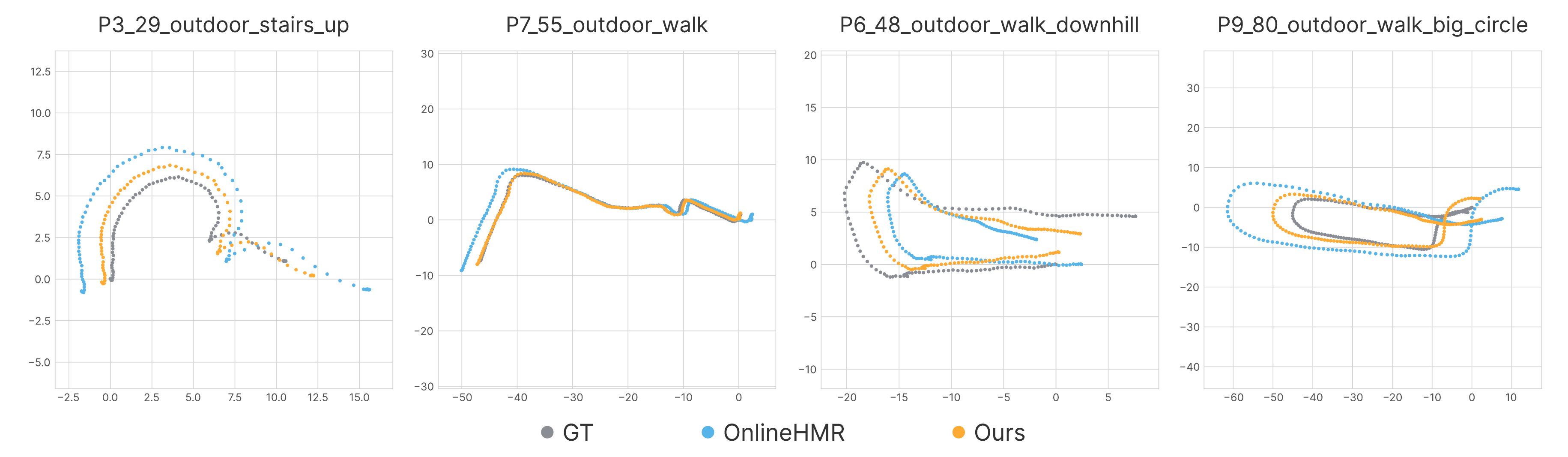}
     \vspace{-20pt}
    \caption{
        \textbf{Global camera trajectories on EMDB-2.}
        Top-down views of GT, OnlineHMR, and Ours on four sequences.
        Coordinates are in meters, with rigid alignment and no rescaling.
    }
    \label{fig:human_camera_trajectory}
    \vspace{-10pt}
\end{figure*}

\paragraph{World-grounded human motion.}
\label{sec:global_motion_results}
EMDB-2 is used for world-coordinate evaluation. Among the online methods in Table~\ref{tab:emdb2_global_motion}, the lowest
WA-MPJPE$_{100}$ and RTE are achieved by our method.
Compared with the published OnlineHMR results, WA-MPJPE$_{100}$ decreases from $93.5$ to $87.2$\,mm,
and RTE from $2.2\%$ to $2.0\%$.
The gains are larger relative to our
reproduction, OnlineHMR$^{*}$ (WA-MPJPE$_{100}$ $124.3$\,mm, RTE $3.6\%$),
which uses the final $60$K-step checkpoint and is evaluated causally on
complete sequences from the first frame (Sec.~\ref{sec:supp_footanchor}). 
The last two rows of Table~\ref{tab:emdb2_global_motion} show that adding
FootAnchor to our pipeline reduces W-MPJPE$_{100}$ by $31.2\%$ and RTE
by $41.2\%$.
We also integrate FootAnchor into OnlineHMR$^{*}$, reducing
W-MPJPE$_{100}$ from $425.8$ to $331.8$\,mm and RTE from $3.6\%$ to
$2.5\%$, while PA-MPJPE remains unchanged. These gains further demonstrate
the effectiveness of FootAnchor and its plug-and-play applicability to
existing world-grounded HMR pipelines.
FootAnchor also adds negligible computational cost leaves the frame
rate of our pipeline essentially unchange (Sec.~\ref{sec:supp_speed}).

\begin{figure*}[t]
    \centering
    \vspace{-3pt}
    \includegraphics[width=\textwidth]{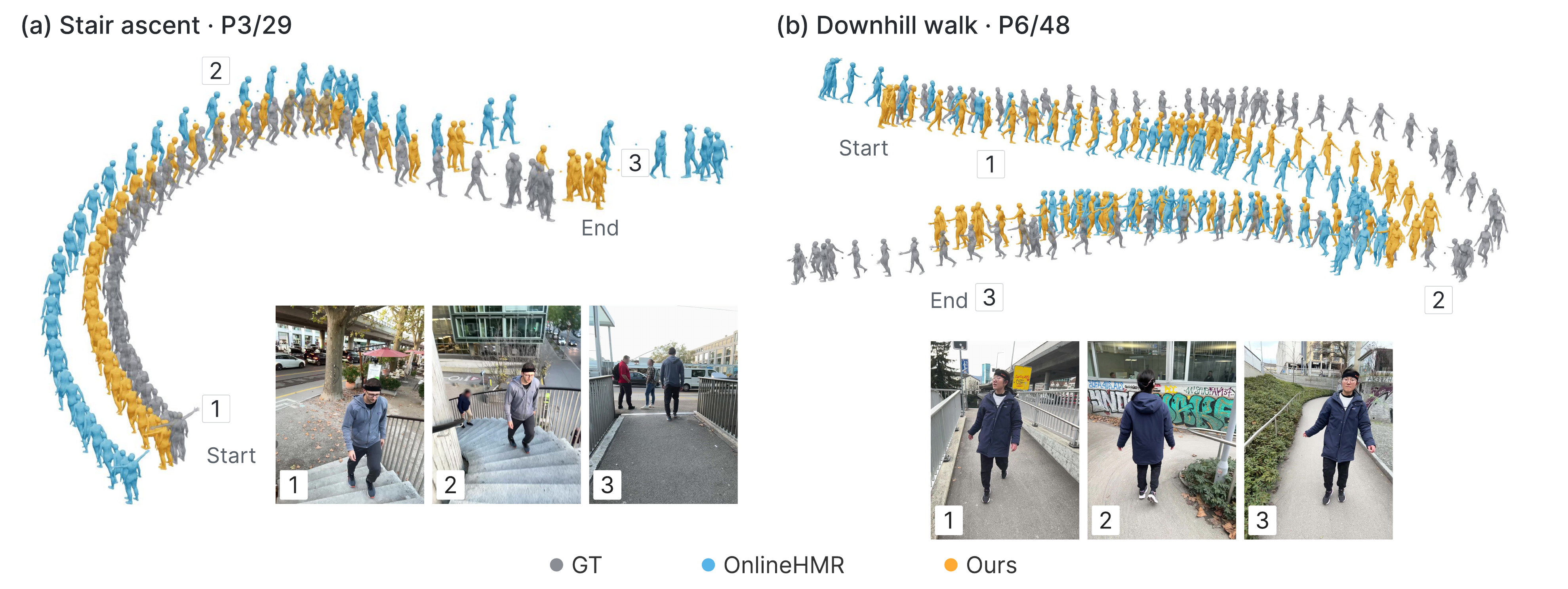}
    \caption{
        \textbf{World-space human trajectories on EMDB-2.}
        OnlineHMR (blue) and Ours (orange) are compared with GT (gray).
    }
    \label{fig:human_trajectory}
    \vspace{-3pt}
\end{figure*}

Our reconstructions more closely follow the ground-truth trajectories
during stair ascent and downhill walking (Fig.~\ref{fig:human_trajectory}).
For camera trajectories, OnlineHMR produces larger extents in the
stair-ascent and circular-walk examples, while our estimates more closely
follow the ground-truth paths (Fig.~\ref{fig:human_camera_trajectory}). By refining the translation scale,
FootAnchor corrects camera displacements and improves camera trajectory
estimation in world coordinates.

\begin{table}[t]
    \caption{
        Ablation study of FootAnchor on EMDB-2 with multiple camera sources
        and human inputs.
    }
    \vspace{-2pt}
    \label{tab:footanchor_ablation}
    \centering
    \footnotesize
    \setlength{\tabcolsep}{1.5pt}
    \renewcommand{\arraystretch}{1.0}
    \begin{tabular*}{\columnwidth}{@{\extracolsep{\fill}}ccccccc@{}}
    \toprule
    Camera & Human & FootAnchor & WA-MPJPE$_{100}$ & W-MPJPE$_{100}$ & RTE & ERVE \\
    \midrule
    \multirow{4}{*}{\rotatebox[origin=c]{90}{SLAM}} & \multirow{2}{*}{Pred.} & -- & 107.3 & 398.0 & 3.4 & 14.3 \\
     & & $\checkmark$ & \textbf{87.2} & \textbf{274.0} & \textbf{2.0} & \textbf{12.6} \\
    \cmidrule(l){2-7}
     & \multirow{2}{*}{GT} & -- & 79.8 & 311.1 & 3.4 & 10.5 \\
     & & $\checkmark$ & \textbf{50.2} & \textbf{147.0} & \textbf{1.9} & \textbf{8.4} \\
    \midrule
    \multirow{2}{*}{\rotatebox[origin=c]{90}{DA3}~\cite{depthanything3}} & \multirow{2}{*}{Pred.} & -- & 112.1 & 451.2 & 3.6 & 14.5 \\
     & & $\checkmark$ & \textbf{90.1} & \textbf{316.3} & \textbf{1.7} & \textbf{13.0} \\
    \bottomrule
    \end{tabular*}
    \vspace{-3pt}
\end{table}

\subsection{Ablation Study}
\label{sec:ablation}

\paragraph{Temporal pose refinement with MotionAdapter.}
Table~\ref{tab:motionadapter_ablation} compares the performance of our
human model trained with and without MotionAdapter. Adding MotionAdapter
reduces acceleration error by $47.0\%$ on 3DPW and $45.9\%$ on EMDB-1,
alongside PA-MPJPE reductions of $1.9$\,mm and $2.7$\,mm, respectively.
These results demonstrate that the recurrent pose corrections of MotionAdapter improve both
temporal consistency and framewise pose accuracy.

\begin{table}[t]
    \caption{
        MotionAdapter improves pose accuracy and temporal consistency. Results are from a single training run per variant.
    }
    \label{tab:motionadapter_ablation}
    \centering
    \footnotesize
    \setlength{\tabcolsep}{1.5pt}
    \renewcommand{\arraystretch}{1.0}
    \begin{tabular*}{\columnwidth}{@{\extracolsep{\fill}}cccccc@{}}
    \toprule
    Dataset & MotionAdapter & PA-MPJPE $\downarrow$ & MPJPE $\downarrow$ & PVE $\downarrow$ & Accel $\downarrow$ \\
    \midrule
    \multirow{2}{*}{3DPW} & -- & 42.1 & 68.3 & 82.8 & 10.0 \\
     & $\checkmark$ & \textbf{40.2} & \textbf{66.8} & \textbf{79.2} & \textbf{5.3} \\
    \midrule
    \multirow{2}{*}{EMDB-1} & -- & 48.0 & 74.3 & 86.9 & 13.3 \\
     & $\checkmark$ & \textbf{45.3} & \textbf{71.1} & \textbf{82.1} & \textbf{7.2} \\
    \bottomrule
    \end{tabular*}
    \vspace{-3pt}
\end{table}

\paragraph{FootAnchor across human and camera inputs.}
We compare results with and without FootAnchor across camera trajectory
sources and human inputs, keeping all other settings fixed within each
comparison (Table~\ref{tab:footanchor_ablation}).
Since FootAnchor derives scale observations from foot positions predicted by the human branch, we expect more accurate human geometry to improve scale
refinement. We test this by replacing the predictions with GT
camera-space geometry while keeping the raw SLAM trajectories fixed.
With GT inputs, FootAnchor reduces W-MPJPE$_{100}$ and RTE by
$52.7\%$ and $44.1\%$, respectively. The larger relative reductions
compared with predicted inputs support this expectation.
We further apply FootAnchor to camera trajectories estimated by
Depth Anything 3 (DA3)~\cite{depthanything3}, keeping the predicted human
inputs unchanged. FootAnchor improves all four metrics, reducing
W-MPJPE$_{100}$ by $29.9\%$ and RTE by $52.8\%$. 

\paragraph{Foot landmark selection.}
We examine the choice of foot landmarks by comparing the combined heel
and toe configuration with heel-only and toe-only variants under
otherwise identical settings (Table~\ref{tab:footanchor_landmarks}).
The combined configuration achieves the lowest errors across all four
metrics. Removing the toe
pair increases W-MPJPE$_{100}$ by $14.3$\,mm, compared with $1.9$\,mm
when the heel is removed. Both groups contribute to the final result, supporting their joint use for scale estimation.
The larger contribution of the toes is consistent with gait biomechanics. The
heel lifts at heel rise, roughly midway through stance, whereas the forefoot
remains planted until toe-off~\cite{perry2010gait}, so the toe landmarks are
stationary over a longer portion of each step.

\begin{table}[t]
    \caption{
        Ablation of foot landmark selection on EMDB-2.
    }
    \label{tab:footanchor_landmarks}
    \centering
    \footnotesize
    \setlength{\tabcolsep}{2pt}
    \begin{tabular*}{\columnwidth}{@{\extracolsep{\fill}}lcccc@{}}
    \toprule
    Landmarks &
    WA-MPJPE$_{100}$ $\downarrow$ &
    W-MPJPE$_{100}$ $\downarrow$ &
    RTE $\downarrow$ &
    ERVE $\downarrow$ \\
    \midrule
    Heel only & 89.7 & 288.3 & 2.2 & 12.9 \\
    Two toes only & 88.1 & 275.9 & 2.0 & 12.7 \\
    Heel + two toes & \textbf{87.2} & \textbf{274.0} & \textbf{2.0} & \textbf{12.6} \\
    \bottomrule
    \end{tabular*}
\end{table}

\begin{table}[t]
\caption{Evaluation of FootAnchor on DigiDogs.}
    \label{tab:footanchor_animal}
    \centering
    \footnotesize
    \setlength{\tabcolsep}{1.5pt}
    \renewcommand{\arraystretch}{1.15}
    \begin{tabular*}{\columnwidth}{@{\extracolsep{\fill}}ccccccc@{}}
    \toprule
    Camera & Dog & FootAnchor & WA-MPJPE$_{100}$ & W-MPJPE$_{100}$ & RTE & ERVE \\
    \midrule
    \multirow{4}{*}{\rotatebox[origin=c]{90}{SLAM}} & \multirow{2}{*}{Pred.} & -- & 134.9 & 872.6 & 15.7 & 43.1 \\
     & & $\checkmark$ & 104.5 & 376.5 & 6.5 & 31.4 \\
    \cmidrule(l){2-7}
     & \multirow{2}{*}{GT} & -- & 123.0 & 1043.4 & 15.3 & 26.6 \\
     & & $\checkmark$ & \textbf{51.2} & \textbf{339.7} & \textbf{5.2} & \textbf{9.9} \\

    \bottomrule
    \end{tabular*}
\end{table}

\begin{figure}[t]
\centering
\includegraphics[width=0.95\linewidth]{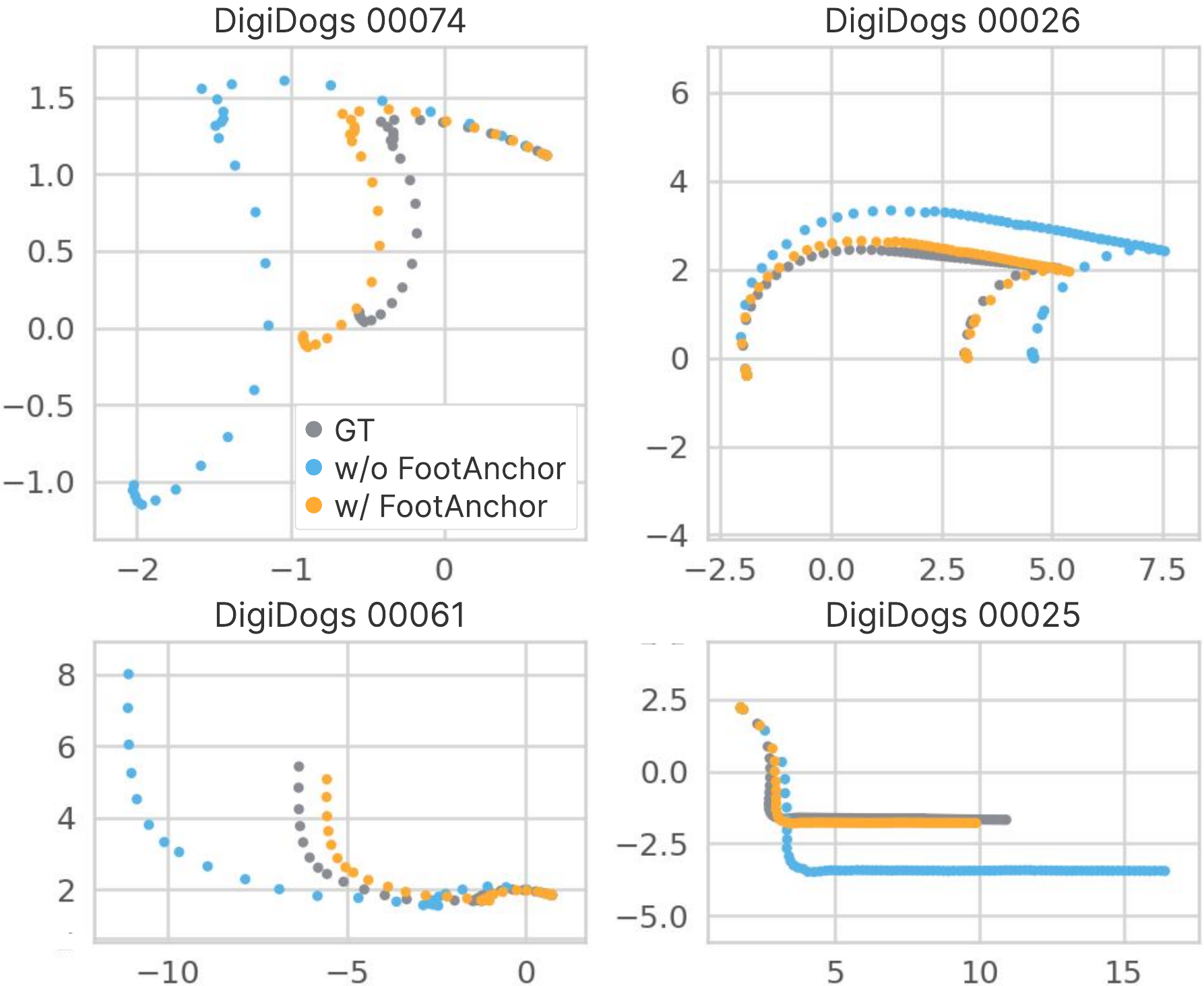}
\caption{Camera trajectories on DigiDogs on selected validation and test sequences.}
\label{fig:dog_cameras}
\vspace{-18pt}
\end{figure}

\paragraph{Experiments on quadrupeds.}
Since FootAnchor only requires metric foot positions, it extends naturally to quadrupeds. In walking gaits, each paw stays on the
ground for more than half of the stride, \ie, the duty factor exceeds
$0.5$~\cite{alexander1984gaits}, so paws provide frequent stationary
intervals. We test the geometric constraint on
DigiDogs~\cite{shooter2024digidogs} with two dog inputs, namely poses
predicted by the DigiDogs model and ground-truth poses
(Table~\ref{tab:footanchor_animal}). Each paw serves as a landmark, and the stance detection and fusion settings are adapted to dogs and selected on the training split (Sec.~\ref{sec:animals}).
FootAnchor improves all four metrics for both inputs, reducing
W-MPJPE$_{100}$ by 56.9\% and 67.4\%, respectively
(Table~\ref{tab:footanchor_animal}, Fig.~\ref{fig:dog_cameras}).

\section{Conclusions}
\label{sec:conclusion}

We presented FootAnchor, a training-free module that refines the
depth-initialized SLAM translation scale for online world-grounded
mesh recovery. It exploits a basic biomechanical regularity, the brief
stationarity of the foot during the stance phase of gait, to obtain metric scale
observations and correct incoming camera displacements without revising
earlier outputs or repeating depth inference. Because FootAnchor depends on periods of foot stance, its benefit can be reduced for
standing or sliding (see Limitations, Sec.~\ref{sec:limitations}). MotionAdapter complements
this geometric refinement by producing temporally coherent poses through
pose-conditioned image features and compact recurrent part states.
Experiments on 3DPW and EMDB-1 show improved pose accuracy and temporal
consistency over OnlineHMR. Controlled comparisons on EMDB-2 demonstrate
that FootAnchor reduces world-frame joint and trajectory errors with both
predicted and ground-truth human inputs, and the same constraint improves
camera trajectories on DigiDogs. More broadly, these results
suggest that the biomechanics of locomotion can supply training-free
geometric constraints for monocular reconstruction.

{
    \small
    \bibliographystyle{ieeenat_fullname}
    \bibliography{main}
}
\clearpage
\setcounter{page}{1}
\maketitlesupplementary

\appendix
\setcounter{figure}{0}
\setcounter{table}{0}
\renewcommand{\thefigure}{\Alph{figure}}
\renewcommand{\thetable}{\Alph{table}}
\renewcommand{\theHfigure}{supp.\arabic{figure}}
\renewcommand{\theHtable}{supp.\arabic{table}}

\section{Implementation Details}
\label{sec:implementation}

\subsection{Human Reconstruction}
\label{sec:supp_human}

\paragraph{Image preprocessing.}
For detected person boxes, we use a square crop whose side length is $1.2$
times the longer side of the box. On 3DPW and EMDB-1, we use the boxes stored
with the benchmark data. Each crop is resized to $256\times256$, and the ViT-H
backbone encodes its central $256\times192$ region into a $16\times12$ patch
grid.

\paragraph{Human model.}
The spatial self-attention module projects each backbone token from width $1280$
to $512$, applies three Transformer blocks with self-attention and an MLP,
then projects back to $1280$. Both projections are token-wise affine maps.
The output projection and pose residual heads have zero-initialized weights
and biases. MotionAdapter has six $128$-dimensional part states and
$0.68$\,M parameters.

\paragraph{Attention block.}
The attention block in Eq.~\ref{eq:part_observation} projects and normalizes
the backbone tokens before cross-attention:
\begin{equation}
\begin{aligned}
&\mathrm{AttnBlock}(\mathbf q,\boldsymbol\Phi)\\
&\quad=\mathrm{LN}_{o}\!\left(
\mathbf q+\mathrm{CA}\!\left(\mathrm{LN}_{q}(\mathbf q),
\mathrm{LN}_{v}(\mathcal P_v(\boldsymbol\Phi))\right)
\right).
\end{aligned}
\label{eq:attention_block}
\end{equation}
Here, $\mathcal P_v$ is an affine projection to width $d=128$, and
$\mathrm{CA}$ is four-head cross-attention using the projected and normalized
tokens as both key and value inputs. Each layer normalization has separate
parameters.

\paragraph{Camera-space reconstruction.}
Following TRAM~\cite{tram}, we convert the crop-camera parameters $\mathbf c_t$
into metric translation $\mathbf T_t$ using the person bounding box and camera
intrinsics. We reconstruct the body mesh from the refined pose and shape with
SMPL and translate it by $\mathbf T_t$ to obtain $\mathbf V_t^c$ in camera
coordinates. Six fixed mesh vertices (the big toe, small toe and heel of each
foot) provide the foot landmarks $\mathbf F_{t,l}$ for
Sec.~\ref{sec:footanchor}.

\subsection{HMR Training and Evaluation}
\label{sec:supp_hmr_settings}

\paragraph{Training procedure.}
We train the backbone, per-frame head, spatial self-attention module and
MotionAdapter jointly, unrolling the same recurrent update used at
inference. Following OnlineHMR~\cite{zhao2026onlinehmr}, we supervise
2D keypoints, 3D joints, SMPL parameters and mesh vertices, with temporal
regularization on joint velocity, joint acceleration and shape variation.

\paragraph{Training objective.}
We use the following weighted objective:
\begin{equation}
\begin{aligned}
\mathcal L={}&5\,\mathcal L_{\mathrm{2D}}+5\,\mathcal L_{\mathrm{3D}}
+\mathcal L_{\mathrm{SMPL}}+\mathcal L_{\mathrm V}\\
&+10\,\mathcal L_{\mathrm{vel}}+5\,\mathcal L_{\mathrm{acc}}
+10\,\mathcal L_{\beta}.
\end{aligned}
\label{eq:hmr_loss}
\end{equation}
Here, $\mathcal L_{\mathrm{2D}}$, $\mathcal L_{\mathrm{3D}}$,
$\mathcal L_{\mathrm{SMPL}}$ and $\mathcal L_{\mathrm V}$ supervise 2D
keypoints, pelvis-relative 3D joints, SMPL parameters and mesh vertices,
respectively. Within $\mathcal L_{\mathrm{SMPL}}$, rotation-matrix and shape
mean-squared errors have weights $2$ and $10^{-3}$ on frames with SMPL labels.
The motion terms $\mathcal L_{\mathrm{vel}}$ and $\mathcal L_{\mathrm{acc}}$
penalize squared first and second temporal differences of predicted
pelvis-relative joints. Each uses the ground-truth joint confidences at the
final frame of the difference as weights and is normalized by their sum.
The shape term $\mathcal L_{\beta}$ sums squared differences between consecutive
shape predictions over all supervised frame pairs in the batch.

\paragraph{Training clips.}
We train the human branch on $16$-frame clips, as in
OnlineHMR~\cite{zhao2026onlinehmr}. Recurrent states are initialized to
zero at the start of each clip. The first two frames initialize the motion
history and are excluded from direct loss computation.

\paragraph{Training settings.}
Starting the backbone and the head from HMR2.0b, we train all parameters for
$60$K iterations with AdamW~\cite{loshchilov2019adamw} and a weight decay of
$0.01$. Each batch holds six clips drawn from
BEDLAM~\cite{black2023bedlam}, Human3.6M~\cite{ionescu2014human36m} and the
3DPW~\cite{vonmarcard2018recovering} training set with probabilities $0.67$,
$0.165$ and $0.165$. The learning rates are $10^{-4}$ for the newly initialized
spatial self-attention module and MotionAdapter, $10^{-5}$ for the head and $5\times10^{-6}$ for the
backbone; all of them are warmed up linearly over the first $3$K iterations
and halved at $40$K and again at $50$K iterations. Gradients are clipped at
norm $1$. Training takes about $7.7$ hours on a single H100 GPU.

\paragraph{Streaming inference.}
States persist over each tracked segment and are reset when a new segment
begins. The six $128$-dimensional states are the human branch's entire
temporal memory, so its memory footprint and computation per frame remain
constant as the video grows. Every network output uses the current and
previous frames only.

\paragraph{Camera-coordinate evaluation.}
OnlineHMR$^{*}$ and Ours are evaluated on 3DPW and EMDB-1
(Table~\ref{tab:onlinehmr_original_camera}). The released OnlineHMR
checkpoint was selected based on the lowest PA-MPJPE on EMDB-1.
To use a common checkpoint selection rule, we reproduce OnlineHMR as
OnlineHMR$^{*}$ and evaluate both OnlineHMR$^{*}$ and Ours using the last
checkpoints after $60$K training steps. Following the released OnlineHMR
implementation, we reset the recurrent state at the start of each
$16$-frame evaluation window and score the remaining $14$ frames after
a two-frame warm-up.

\subsection{FootAnchor}
\label{sec:supp_footanchor}

\paragraph{World-coordinate evaluation.}
In Table~\ref{tab:emdb2_global_motion}, OnlineHMR$^{*}$ denotes our reproduction using the official
OnlineHMR~\cite{zhao2026onlinehmr} implementation. We retain its
cumulative shape estimation and 13-frame one-sided Gaussian filter
($\sigma=3$) for root-translation smoothing. Our pipeline uses the human model evaluated in
Table~\ref{tab:onlinehmr_original_camera}, per-frame shape predictions,
and the same Gaussian filter with a shorter 8-frame window.
The released OnlineHMR implementation scales its first output using the mean of its first two scale estimates. Our SLAM-based variants are evaluated on complete sequences with zero lookahead: the first frame uses its own estimate, and the two-frame mean becomes the fixed baseline $b$ from the second frame onward.

For the GT-human rows in Table~\ref{tab:footanchor_ablation}, we
reconstruct camera-space bodies using gender-specific SMPL. These rows
provide an oracle-input reference under estimated SLAM cameras, with
camera and scale-estimation errors still present. DA3 camera translations are treated as metric. For both camera sources, FootAnchor uses a 10-frame window and a fusion
gain $\alpha=0.05$.

\paragraph{FootAnchor acceptance rules.}
We detail the acceptance checks used in Algorithm~\ref{alg:footanchor}.
We convert camera positions to meters using the depth baseline $b$.
Within each window, their RMS distance from the average camera position
must be at least $4$\,cm.
After applying the estimated scale, we measure each foot landmark's
distance from its average world position within the window.
The RMS of these distances must not exceed $5$\,cm
(Eq.~\ref{eq:footanchor_centered}).
Mutually consistent group estimates are combined by a weighted mean.
An observation is confirmed by a consistent estimate from the same foot
in the preceding frame. The confirmed observation is clipped to
$[0.70,\,1.45]\,b$ before being fused with the scale state.
When no observation is confirmed, we keep the current scale.
If this continues, the scale gradually returns to the depth baseline.

\begin{algorithm}[t]
\caption{FootAnchor scale update at frame $t$.}
\label{alg:footanchor}
\small
\begin{algorithmic}[1]
\Require camera centers and foot landmarks in $\mathcal W_t$; baseline $b$;
  state $s_{t-1}$
\Ensure state $s_t$ and camera center $\widehat{\mathbf C}_t$
\For{each landmark group $g$}
  \State $\hat s_{t,g}\gets$ scale that best keeps group $g$ stationary over
    $\mathcal W_t$
  \State accept it if camera motion is sufficient and the residual RMS is small
  \State $w_g\gets\big(\hat s_{t,g}/\mathrm{SE}(\hat s_{t,g})\big)^2$
    \Comment{SE: standard error}
\EndFor
\If{the accepted $\hat s_{t,g}$ satisfy $\max\le 1.15\,\min$}
  \State $\log z_t\gets\sum_g w_g\log\hat s_{t,g}\big/\sum_g w_g$
\EndIf
\If{$z_t$ is confirmed by $z_{t-1}$ from the same foot}
    \State $s^{\mathrm{obs}}_t\gets\sqrt{z_t\,z_{t-1}}$, clipped around $b$
  \State $\log s_t\gets(1-\alpha)\log s_{t-1}+\alpha\log s^{\mathrm{obs}}_t$
\Else
  \State $s_t\gets s_{t-1}$ \Comment{decays toward $b$ after a long gap}
\EndIf
\State $\widehat{\mathbf C}_t\gets\widehat{\mathbf C}_{t-1}
  +s_t(\mathbf C_t-\mathbf C_{t-1})$
\end{algorithmic}
\end{algorithm}

\section{Additional Ablation Studies}
\label{sec:supp_ablation}

\subsection{Sensitivity to the Fusion Gain}
\label{sec:supp_alpha}

Gradual scale fusion with $\alpha=0.05$ reduces WA-MPJPE$_{100}$,
W-MPJPE$_{100}$ and ERVE compared with directly adopting confirmed
observations ($\alpha=1$), with the same RTE at the reported precision
(Table~\ref{tab:alpha_ablation}). We evaluated six fusion gains on
EMDB-2, keeping the FootAnchor window fixed at $N=10$ and all other settings
unchanged. The gain $\alpha$ controls the weight of each confirmed observation
when updating the scale state in log space. Our default $\alpha=0.05$
yields the lowest WA-MPJPE$_{100}$ and shares the lowest reported ERVE
with $\alpha=0.10$. The lowest W-MPJPE$_{100}$ and RTE occur at
$\alpha=0.10$ and $\alpha=0.20$, respectively.
FootAnchor improves all four metrics over the baseline at every tested value of \(\alpha\), suggesting that its benefits do not require precise tuning of the fusion gain.

\begin{table}[t]
    \caption{
        Effect of the FootAnchor fusion gain on EMDB-2.
        All variants share identical human predictions, raw camera trajectories,
        and the full-sequence causal evaluation protocol.
        The baseline retains the same two-frame scale initialization while
        disabling FootAnchor updates.
        WA-MPJPE$_{100}$ and W-MPJPE$_{100}$ are in mm; ERVE is in mm/frame.
        Lower is better for all metrics. Best results are bold.
    }
    \label{tab:alpha_ablation}
    \centering
    \footnotesize
    \setlength{\tabcolsep}{2pt}
    \begin{tabular*}{\columnwidth}{@{\extracolsep{\fill}}lcccc@{}}
    \toprule
    Fusion gain $\alpha$ & WA-MPJPE$_{100}$ & W-MPJPE$_{100}$ & RTE (\%) & ERVE \\
    \midrule
    w/o FootAnchor & 107.3 & 398.0 & 3.4 & 14.3 \\
    \midrule
    $0.01$ & 90.3 & 288.9 & 2.2 & 12.8 \\
    $0.05$ (default) & \textbf{87.2} & 274.0 & 2.0 & \textbf{12.6} \\
    $0.10$ & 87.3 & \textbf{273.3} & 2.0 & \textbf{12.6} \\
    $0.20$ & 88.1 & 274.5 & \textbf{1.9} & 12.7 \\
    $0.50$ & 89.6 & 277.4 & 2.0 & 12.8 \\
    $1.00$ & 90.4 & 279.6 & 2.0 & 12.9 \\
    \bottomrule
    \end{tabular*}
\end{table}

\subsection{Sensitivity to Predicted Body Scale}
\label{sec:supp_body_scale}

FootAnchor uses predicted foot positions to estimate camera translation
scale. To examine its sensitivity to errors in human geometry, we scale
each predicted mesh on EMDB-2 uniformly about the camera center by a
factor $k_{\mathrm{body}}$ ranging from $0.8$ to $1.2$. We apply the same factor $k_{\mathrm{body}}$ to
every frame of a sequence, introducing a persistent bias in both body
size and depth while preserving the image projection.

As shown in Table~\ref{tab:body_scale_ablation}, FootAnchor reduces aggregate
RTE from $3.4\%$ to $2.0\%$ at the original body scale ($k_{\mathrm{body}}=1.0$). The gain
is smaller at both ends of the tested range, especially when body size is
underestimated. At $k_{\mathrm{body}}=0.8$, RTE is about $3.4\%$ for both methods, but
FootAnchor still reduces ERVE from $14.0$ to $13.0$ mm/frame, indicating
more accurate frame-to-frame root motion. At $k_{\mathrm{body}}=1.2$, FootAnchor reduces
RTE from $3.6\%$ to $3.0\%$.
FootAnchor yields lower ERVE at all seven body scales.
Together with the results using ground-truth human meshes in
Table~\ref{tab:footanchor_ablation}, these findings suggest that FootAnchor
can yield larger gains in trajectory accuracy with more accurate human
body predictions.

\begin{table}[t]
    \caption{
        Sensitivity of FootAnchor to body scale on EMDB-2.
        At each $k_{\mathrm{body}}$, both variants use the same scaled mesh for evaluation
        ($k_{\mathrm{body}}=1.0$ denotes the original prediction). The baseline (w/o) keeps
        the depth-initialized scale fixed. FootAnchor (w/) refines it using
        foot landmarks from that mesh.
    }
    \label{tab:body_scale_ablation}
    \centering
    \footnotesize
    \begin{tabularx}{\columnwidth}{@{}l*{4}{>{\centering\arraybackslash}X}}
    \toprule
    \multirow{2}{*}{Body scale $k_{\mathrm{body}}$} & \multicolumn{2}{c}{RTE (\%) $\downarrow$} & \multicolumn{2}{c}{ERVE (mm/frame) $\downarrow$} \\
    \cmidrule(l{2pt}r{2pt}){2-3}\cmidrule(l{2pt}r{2pt}){4-5}
    & w/o & w/ & w/o & w/ \\
    \midrule
    $0.80$ & 3.4 & 3.4 & 14.0 & \textbf{13.0} \\
    $0.90$ & 3.4 & \textbf{2.6} & 14.0 & \textbf{12.6} \\
    $0.95$ & 3.4 & \textbf{2.2} & 14.1 & \textbf{12.6} \\
    $1.00$ & 3.4 & \textbf{2.0} & 14.3 & \textbf{12.6} \\
    $1.05$ & 3.5 & \textbf{2.0} & 14.5 & \textbf{12.9} \\
    $1.10$ & 3.5 & \textbf{2.2} & 14.8 & \textbf{13.3} \\
    $1.20$ & 3.6 & \textbf{3.0} & 15.5 & \textbf{14.4} \\
    \bottomrule
    \end{tabularx}
\end{table}

\subsection{Sensitivity to Camera Scale Initialization}
\label{sec:supp_initial_scale}

We test whether FootAnchor can compensate for errors in the initial camera translation scale.
On EMDB-2, we multiplied the depth-based scale estimates from the first two frames of each
sequence by a common factor $k_{\mathrm{init}}$ while keeping the predicted human meshes and unscaled
camera trajectory fixed. As shown in Table~\ref{tab:initial_scale_ablation}, FootAnchor improves all four global
motion metrics at every tested multiplier. Across the six perturbed initializations
($k_{\mathrm{init}}\ne 1.0$), it reduces RTE by $33.3\%$ to $52.6\%$ and W-MPJPE$_{100}$ by
$27.0\%$ to $41.8\%$ relative to the fixed-scale baseline at the same $k_{\mathrm{init}}$.
For every tested multiplier from $0.7$ to $1.3$, FootAnchor achieves lower RTE and
W-MPJPE$_{100}$ than the unperturbed fixed-scale baseline ($k_{\mathrm{init}}=1.0$). These results show that FootAnchor can use foot observations to partially compensate
for both upward and downward biases in the initial camera translation scale.

\begin{table}[t]
    \caption{Sensitivity to the initial camera translation scale on all 25 EMDB-2 sequences.
    At each $k_{\mathrm{init}}$, the baseline (w/o) keeps the perturbed depth scale fixed and
    FootAnchor (w/) refines it online using foot observations.
    The original initialization corresponds to $k_{\mathrm{init}}=1.0$.}
    \label{tab:initial_scale_ablation}
    \centering
    \footnotesize
    \setlength{\tabcolsep}{1.2pt}
    \begin{tabular*}{\columnwidth}{@{\extracolsep{\fill}}*{9}{c}@{}}
    \toprule
    \multirow{2}{*}{$k_{\mathrm{init}}$} & \multicolumn{2}{c}{WA-MPJPE$_{100}$ $\downarrow$}
    & \multicolumn{2}{c}{W-MPJPE$_{100}$ $\downarrow$}
    & \multicolumn{2}{c}{RTE $\downarrow$} & \multicolumn{2}{c}{ERVE $\downarrow$} \\
    \cmidrule(lr){2-3}\cmidrule(lr){4-5}\cmidrule(lr){6-7}\cmidrule(l){8-9}
    & w/o & w/ & w/o & w/ & w/o & w/ & w/o & w/ \\
    \midrule
    $0.6$ & 207.6 & \textbf{144.6} & 576.0 & \textbf{420.3} & 6.6 & \textbf{4.4} & 16.4 & \textbf{14.3} \\
    $0.7$ & 165.3 & \textbf{114.9} & 481.0 & \textbf{342.6} & 5.3 & \textbf{3.2} & 15.1 & \textbf{13.3} \\
    $0.85$ & 123.7 & \textbf{93.7} & 397.3 & \textbf{285.5} & 3.9 & \textbf{2.3} & 14.0 & \textbf{12.7} \\
    $1.0$ & 107.3 & \textbf{87.2} & 398.0 & \textbf{274.0} & 3.4 & \textbf{2.0} & 14.3 & \textbf{12.6} \\
    $1.15$ & 113.1 & \textbf{88.7} & 489.0 & \textbf{303.3} & 4.1 & \textbf{2.2} & 15.8 & \textbf{13.1} \\
    $1.3$ & 130.4 & \textbf{95.7} & 639.1 & \textbf{371.7} & 5.7 & \textbf{2.7} & 18.2 & \textbf{14.2} \\
    $1.6$ & 170.5 & \textbf{120.2} & 1006.0 & \textbf{612.2} & 10.0 & \textbf{4.9} & 24.7 & \textbf{18.3} \\
    \bottomrule
    \end{tabular*}
\end{table}

\subsection{Foot Stationarity in Confirmed Windows}
\label{sec:supp_stance}

FootAnchor has no contact detector. It retains a landmark group when the
predicted landmarks fit a fixed world position within the window
(Eq.~\ref{eq:footanchor_centered}). A window is confirmed when its
observation updates the scale state (Eq.~\ref{eq:footanchor_fusion}). We test on EMDB-2 whether the landmarks retained in confirmed windows are
stationary in the ground truth, and whether the confirmed observations move
the scale toward the ground-truth scale.
FootAnchor uses predicted meshes and SLAM camera poses. We reconstruct the six foot
landmarks used by FootAnchor from the ground-truth SMPL parameters. A
landmark group is stationary in a frame when all its landmarks move slower
than $v_{\mathrm{th}}=0.30$\,m/s, and a foot is
stationary when its heel or toe group is.
This threshold ($1$\,cm per frame at $30$\,fps) allows for the jitter of
the ground-truth foot positions, which is a few millimeters per frame.

As shown in Table~\ref{tab:supp_stance}, retained groups are stationary
in $61.1\%$ of frames on average within confirmed windows, compared with
$30.8\%$ across all groups and all windows. In confirmed windows where
only one foot contributes, that foot is stationary for more frames than
the other foot in $96.2\%$ of cases, excluding windows in which both feet are stationary for the
same number of frames. These results suggest that FootAnchor favors scale observations from
stationary foot landmarks.
This supports the use of brief periods of foot stationarity as a geometric
cue for estimating camera translation scale.

Fusing confirmed observations also brings the estimated camera translation
scale closer to the ground truth. To evaluate the fused scale $s_t$, we fit
a similarity transform that aligns the SLAM camera centers to their
ground-truth positions over a 61-frame window centered at $t$.
Because this alignment is ill-conditioned for a nearly static camera, we
use the fitted scale $s_t^*$ as a reference only when the RMS distance of
the ground-truth camera centers from their window mean is at least
$0.10$\,m. The mean relative error, computed from the per-frame errors
$\exp(|\log(s/s_t^*)|)-1$, is $13.5\%$ for the fused scale $s=s_t$ and
$24.4\%$ for the depth baseline $s=b$. 
These results show that FootAnchor improves the accuracy of camera translation scale estimates.

\begin{table}[t]
    \caption{
        Foot stationarity and scale accuracy on EMDB-2. Ratio is the
        stationary-frame percentage for Confirmed divided by that for
        All windows. Stationary foot is the
        percentage of confirmed windows with one contributing foot in which
        that foot is stationary for more frames than the other foot,
        excluding ties. Scale error is the mean relative error of the fused
        scale $s_t$ and of the depth baseline $b$ with respect to $s_t^*$,
        with the lower error in bold. Mixed includes a rocking chair
        sequence, a parkour sequence, and one with sitting, lying, and
        walking. The running and skateboarding sequences each have fewer
        than ten confirmed windows and are included only in All.
    }
    \label{tab:supp_stance}
    \centering
    \footnotesize
    \setlength{\tabcolsep}{3pt}
    \resizebox{\columnwidth}{!}{%
    \begin{tabular}{@{}lccccccc@{}}
    \toprule
    & & \multicolumn{3}{c}{Stationary} & & \multicolumn{2}{c}{Scale error (\%) $\downarrow$} \\
    \cmidrule(lr){3-5}\cmidrule(l){7-8}
    Activity & Seq. & Confirmed (\%) & All windows (\%) & Ratio $\uparrow$ & Stationary foot (\%) $\uparrow$ & $s_t$ & $b$ \\
    \midrule
    Walking & 14 & 62.2 & 32.9 & 1.89 & 96.5 & \textbf{10.9} & 24.1 \\
    Stairs & 6 & 47.9 & 31.1 & 1.54 & 95.0 & \textbf{28.8} & 37.7 \\
    Mixed & 3 & 57.2 & 29.7 & 1.93 & 94.7 & \textbf{11.1} & 14.9 \\
    \midrule
    All & 25 & 61.1 & 30.8 & 1.98 & 96.2 & \textbf{13.5} & 24.4 \\
    \bottomrule
    \end{tabular}
    }
\end{table}

\subsection{FootAnchor on the Released OnlineHMR Results}
\label{sec:supp_released_onlinehmr}

In Table~\ref{tab:emdb2_global_motion}, OnlineHMR$^{*}$ denotes our
reproduction using the official OnlineHMR~\cite{zhao2026onlinehmr}
implementation. We evaluate both our reproduction and our method on
complete EMDB-2 sequences from the first frame, using the same metrics
and zero lookahead.

The OnlineHMR authors also provide their predicted camera trajectories
and human meshes for EMDB-2. We evaluate these released predictions with
and without FootAnchor under two protocols (Table~\ref{tab:released_onlinehmr}).
Both exclude the first frame of each sequence, following the
official OnlineHMR evaluation script. The OnlineHMR protocol assigns every frame the average shape over
the whole sequence and smooths the root trajectory with a symmetric Gaussian
filter. With FootAnchor
disabled, the official script uses the mean of the first two available scale
estimates as a fixed scale for all camera translations.
As these steps rely on future frames, this protocol is not strictly online.
Our protocol is strictly causal. It uses per-frame shape predictions, smooths
the root trajectory with a one-sided Gaussian filter, and initializes the
scale with zero lookahead. With FootAnchor, the scale is
updated online under both protocols.

As shown in Table~\ref{tab:released_onlinehmr}, FootAnchor reduces
W-MPJPE$_{100}$ by $14.5\%$ under the OnlineHMR protocol and by $14.4\%$
under our causal protocol.
RTE decreases by $27.3\%$ under both protocols.
These results further demonstrate the effectiveness of FootAnchor in improving global pose accuracy.

\begin{table}[t]
    \caption{
        FootAnchor on the released OnlineHMR~\cite{zhao2026onlinehmr}
        results on EMDB-2. All rows use the released human meshes and camera
        rotations. FootAnchor updates only the camera translation scale.
        The OnlineHMR protocol uses future frames. Our protocol is strictly
        causal.
    }
    \label{tab:released_onlinehmr}
    \centering
    \footnotesize
    \setlength{\tabcolsep}{3pt}
    \resizebox{\columnwidth}{!}{%
    \begin{tabular}{@{}lccccc@{}}
    \toprule
    Protocol & FootAnchor & WA-MPJPE$_{100}$ $\downarrow$ & W-MPJPE$_{100}$ $\downarrow$ & RTE $\downarrow$ & ERVE $\downarrow$ \\
    \midrule
    \multirow{2}{*}{OnlineHMR} & -- & 93.5 & 310.4 & 2.2 & 12.4 \\
     & $\checkmark$ & \textbf{85.0} & \textbf{265.5} & \textbf{1.6} & \textbf{11.8} \\
    \midrule
    \multirow{2}{*}{Ours} & -- & 97.6 & 315.6 & 2.2 & 15.2 \\
     & $\checkmark$ & \textbf{89.3} & \textbf{270.2} & \textbf{1.6} & \textbf{14.7} \\
    \bottomrule
    \end{tabular}
    }
\end{table}

\section{Inference Speed}
\label{sec:supp_speed}

In principle, FootAnchor adds only a negligible computational cost. It requires no additional network inference and estimates the metric scale through geometric computation on the foot landmarks already predicted by the human branch. To verify this, we compared the inference speed and accuracy of the released OnlineHMR model and our pipeline, with and without FootAnchor, on EMDB-2 P7/55 (Table~\ref{tab:inference_speed}). Adding FootAnchor leaves the frame rate of both pipelines essentially unchanged while reducing all four errors (rows~1 and~2, rows~4 and~5). Both a metric depth model and FootAnchor can estimate the scale online, but FootAnchor is far more lightweight.
Replacing FootAnchor in our pipeline with a per-frame MoGe-2~\cite{wang2025moge2} depth update (row~3) lowers the frame rate from $2.26$ to $1.66$\,FPS, yet yields higher errors than simply keeping the initial scale (row~4).

\begin{table}[t]
    \caption{
        Inference speed and accuracy on EMDB-2 P7/55 ($1440\times1920$,
        $2179$ frames) with a single RTX 4090 GPU.  }
    \label{tab:inference_speed}
    \centering
    \footnotesize
    \setlength{\tabcolsep}{3pt}
    \resizebox{\columnwidth}{!}{%
    \begin{tabular}{@{}clccccc@{}}
    \toprule
    \# & Method & FPS $\uparrow$ & WA-MPJPE$_{100}$ $\downarrow$ & W-MPJPE$_{100}$ $\downarrow$ & RTE $\downarrow$ & ERVE $\downarrow$ \\
    \midrule
    1 & OnlineHMR~\cite{zhao2026onlinehmr} & 1.99 & 99.8 & 369.9 & 4.0 & 15.9 \\
    2 & OnlineHMR w/ FootAnchor & 1.97 & 95.3 & 288.5 & 2.9 & 15.0 \\
    \midrule
    3 & Ours w/ per-frame depth & 1.66 & 102.2 & 438.5 & 5.5 & 15.9 \\
    4 & Ours w/o FootAnchor & 2.27 & 88.3 & 344.0 & 4.0 & 14.2 \\
    5 & \textbf{Ours w/ FootAnchor} & 2.26 & \textbf{87.5} & \textbf{257.9} & \textbf{1.2} & \textbf{12.2} \\
    \bottomrule
    \end{tabular}
    }
\end{table}

\section{Additional Visualization Results on Humans}
\begin{figure*}[htbp]
    \centering
    \includegraphics[width=\textwidth]{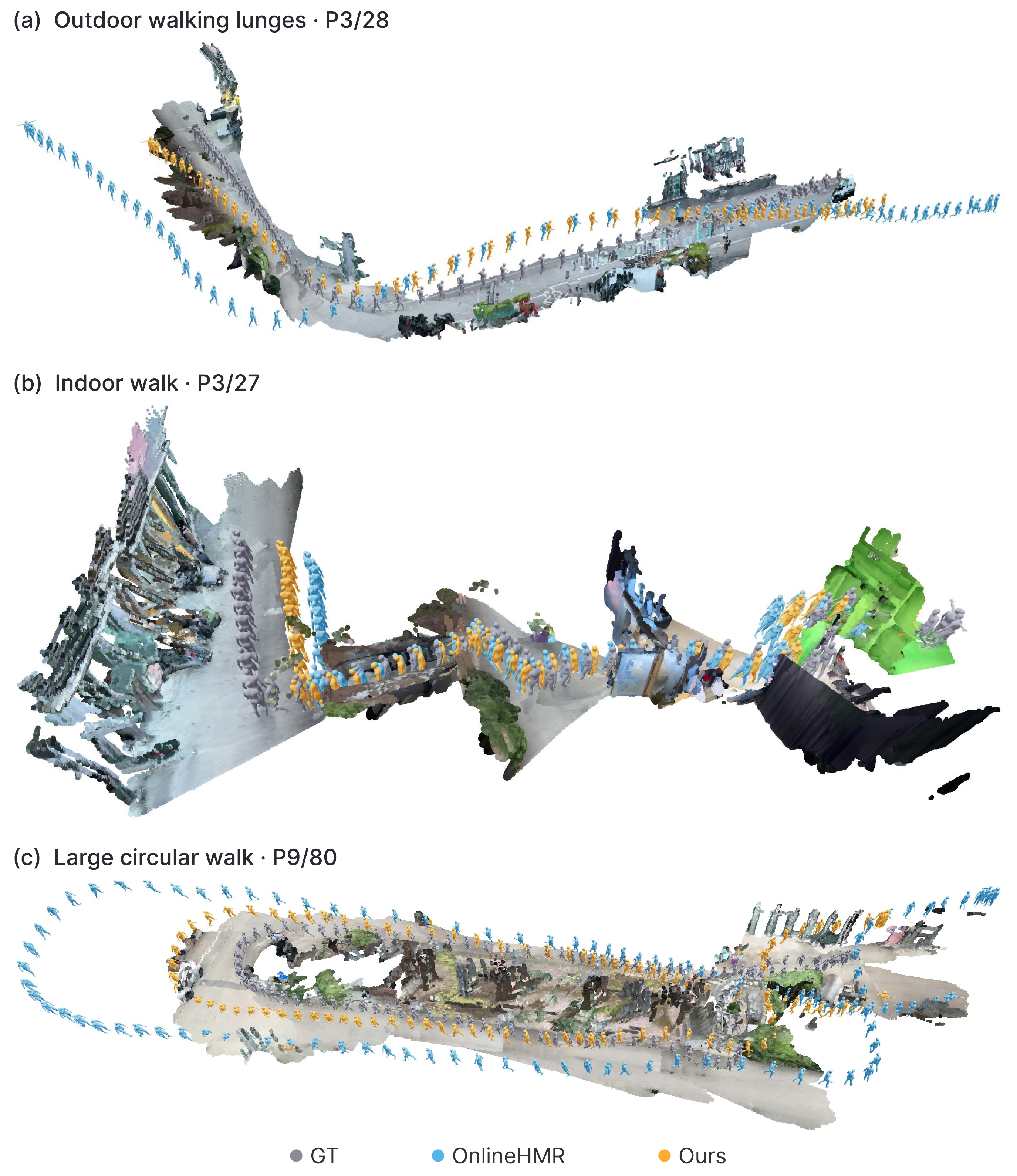}
    \caption{\textbf{World-space human trajectories on EMDB-2.}
    Gray meshes show ground truth, blue meshes show OnlineHMR, and orange meshes show our predictions for (a) outdoor walking lunges (P3/28), (b) an indoor walk (P3/27), and (c) a large circular walk (P9/80).}
    \label{fig:supp_emdb2_humans}
\end{figure*}

\begin{figure*}[htbp]
    \centering
    \includegraphics[width=\linewidth]{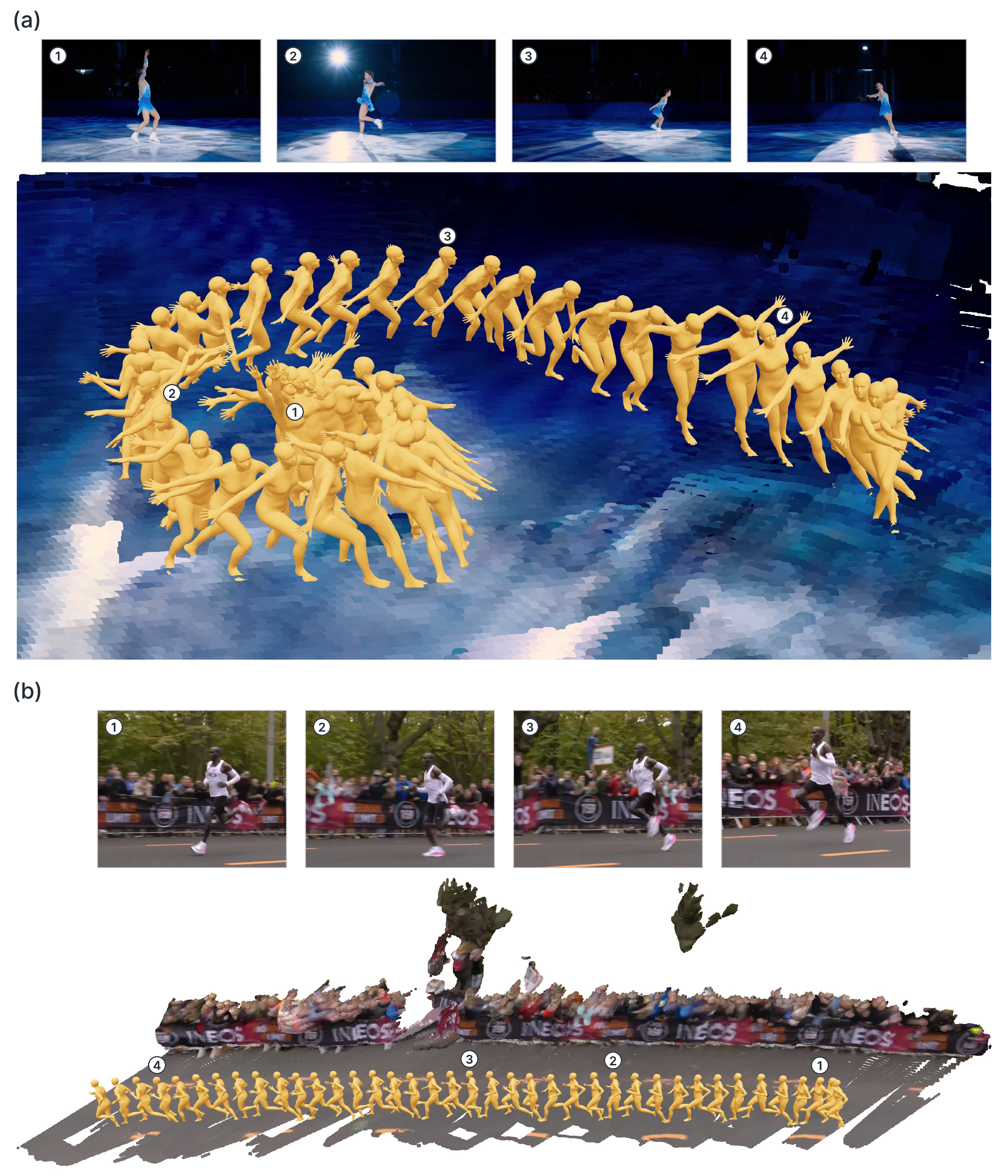}
    \caption{\textbf{World-space human trajectories in the wild.}
    In (a) figure skating and (b) road running, matching numbers link the input frames to the corresponding orange meshes.}
    \label{fig:supp_in_the_wild_demo}
\end{figure*}

Here we provide additional visual comparisons with OnlineHMR on three EMDB-2 sequences (Figure~\ref{fig:supp_emdb2_humans}).
Each panel overlays both predictions with the ground-truth meshes in the reconstructed scene.
On the circular walk in panel~(c), OnlineHMR traces a wider loop than the ground truth, while our trajectory follows the ground-truth path more closely.
We also provide the visualization results on in-the-wild videos using our pipeline, as shown in Figure~\ref{fig:supp_in_the_wild_demo}.
The reconstructions capture both articulated motion and travel through the scene, from the skater's turns on the ice to the runner's successive strides along the road.

\section{Experiments on Animals}
\label{sec:animals}

\subsection{Dataset}
Evaluating FootAnchor requires videos in which both the camera and the animal move, together with ground-truth 3D poses of the animal in world coordinates. To our knowledge, DigiDogs~\cite{shooter2024digidogs} is the only public dataset that meets all three requirements. It is a synthetic dataset rendered from a video game, providing ground-truth 3D skeletons and camera trajectories at 30\,fps, from which world-coordinate poses follow directly. We use $960\times540$ frames with the true focal length (579.4\,px); sequences span 150--600 frames (5--20\,s). Since the translation scale is unobservable under a static camera, we retain the sequences whose ground-truth camera travels more than 0.5\,m, yielding 51 training and 48 validation and test sequences from the official split. All hyperparameters are selected on the training split, and results are reported on the validation and test splits.

\subsection{3D Mesh and Pose}
\label{sec:animals_inputs}

We use three dog inputs that differ in the accuracy of their metric paws: 3D poses predicted by the DigiDogs model, 3D meshes predicted by PRIMA, and ground-truth 3D poses.

\paragraph{Predicted pose.}
For each joint, the released DigiDogs model~\cite{shooter2024digidogs} predicts image coordinates and a normalized depth, which we decode to metric camera-space positions with the focal length, so the root depth is predicted directly. The paw landmarks are the toe-tip joints, in line with the human toe landmarks (Table~\ref{tab:footanchor_landmarks}).

\paragraph{Predicted mesh.}
PRIMA~\cite{yu2026prima} predicts SMAL~\cite{smalZuffi:CVPR:2017} parameters and a weak-perspective camera $(s_c, t_x, t_y)$. As in human mesh recovery, the root depth follows from the focal length $f$ and the crop size $B$ as $t_z = 2f/(s_c B)$. Since size and depth are coupled in a single image, a dog predicted too large is also placed too far. We therefore rescale the mesh about the camera center, which preserves its projection, by
\begin{equation}
r_t = \operatorname{median}_{\tau}\, z^{\mathrm{DD}}_{\tau}/z^{\mathrm{PRIMA}}_{\tau},
\label{eq:prima_size}
\end{equation}
the ratio of the pelvis depth predicted by the DigiDogs model to the PRIMA root depth, computed causally over the first frames. The paw landmarks are vertices at the paw tips.

\paragraph{Ground-truth pose.}
As with the ground-truth human inputs in Table~\ref{tab:footanchor_ablation}, we also use the ground-truth skeleton to isolate FootAnchor from pose errors, while the camera and scale-estimation errors remain.

\subsection{Implementation}
\label{sec:animals_impl}

Cameras come from MASt3R-SLAM~\cite{murai2025mast3rslam} with the two-frame MoGe-2~\cite{wang2025moge2} scale as the baseline, shared by all dog inputs of a sequence. The scale model (Eqs.~\ref{eq:footanchor_world_point}--~\ref{eq:footanchor_increment}) is unchanged; we only adapt how paw observations are selected and fused, with the same settings for all dog inputs.

\paragraph{Paw observations.}
The residual test used for humans (Sec.~\ref{sec:supp_footanchor}) cannot reject swinging paws: when the camera follows the dog, a swinging paw moves nearly parallel to the camera, and Eq.~\ref{eq:footanchor_objective} fits it with a small residual at a wrong scale. We therefore use a paw only during stance, \ie, while it stays close to the ground and nearly static in the body frame, with thresholds in body lengths instead of centimeters. Since a dog's stance is often shorter than the human window, each stance episode gets its own anchor (Eq.~\ref{eq:footanchor_temporal_means}), and recent episodes are pooled into a single least-squares estimate. Predicted paws are additionally smoothed by a causal exponential moving average for scale estimation only.

\paragraph{Fusion.}
Pooled observations are less noisy than single-window human observations, so we use a larger gain in Eq.~\ref{eq:footanchor_fusion}, to which the result is insensitive as for humans (Sec.~\ref{sec:supp_alpha}). Since MoGe-2 often overestimates the dog scale beyond the human bounds (Sec.~\ref{sec:supp_footanchor}), we lower the lower bound.

\subsection{Results}

As shown in Table~\ref{tab:animal_mesh} and Table~\ref{tab:footanchor_animal}, FootAnchor reduces W-MPJPE$_{100}$ and RTE for all dog inputs, \eg, W-MPJPE$_{100}$ by 30.2\%, 56.9\% and 67.4\% with PRIMA meshes, predicted poses and ground-truth poses, respectively. As for humans (Table~\ref{tab:footanchor_ablation}), more accurate paws yield larger gains. WA-MPJPE$_{100}$ slightly increases with PRIMA meshes: its per-segment similarity alignment absorbs a constant scale error but not scale changes within a segment, which are larger with noisier paws.

\begin{table}[b]
    \caption{
        Effect of FootAnchor on DigiDogs with PRIMA meshes. We rescale the PRIMA meshes using the pelvis depth predicted by the
DigiDogs model (Eq.~\ref{eq:prima_size}).
    }
    \label{tab:animal_mesh}
    \centering
    \footnotesize
    \setlength{\tabcolsep}{3pt}
    \begin{tabular*}{\columnwidth}{@{\extracolsep{\fill}}ccccc@{}}
    \toprule
    FootAnchor & WA-MPJPE$_{100}$ & W-MPJPE$_{100}$ & RTE & ERVE \\
    \midrule
    -- & 168.6 & 858.7 & 16.3 & 70.3 \\
    $\checkmark$ & 188.8 & 599.2 & 8.8 & 60.9 \\
    \bottomrule
    \end{tabular*}
\end{table}

As shown in Table~\ref{tab:footanchor_animal}, the predicted dog poses yield lower W-MPJPE$_{100}$ than ground-truth poses without FootAnchor. MoGe-2 mostly overestimates the scale, while the DigiDogs model also tends to place the dog too far, so the two errors partly cancel in the world trajectory. Once FootAnchor corrects the scale, only the depth error of the predicted pose remains, and ground-truth poses become the best.

\begin{figure*}[t]
\centering
\includegraphics[width=\textwidth]{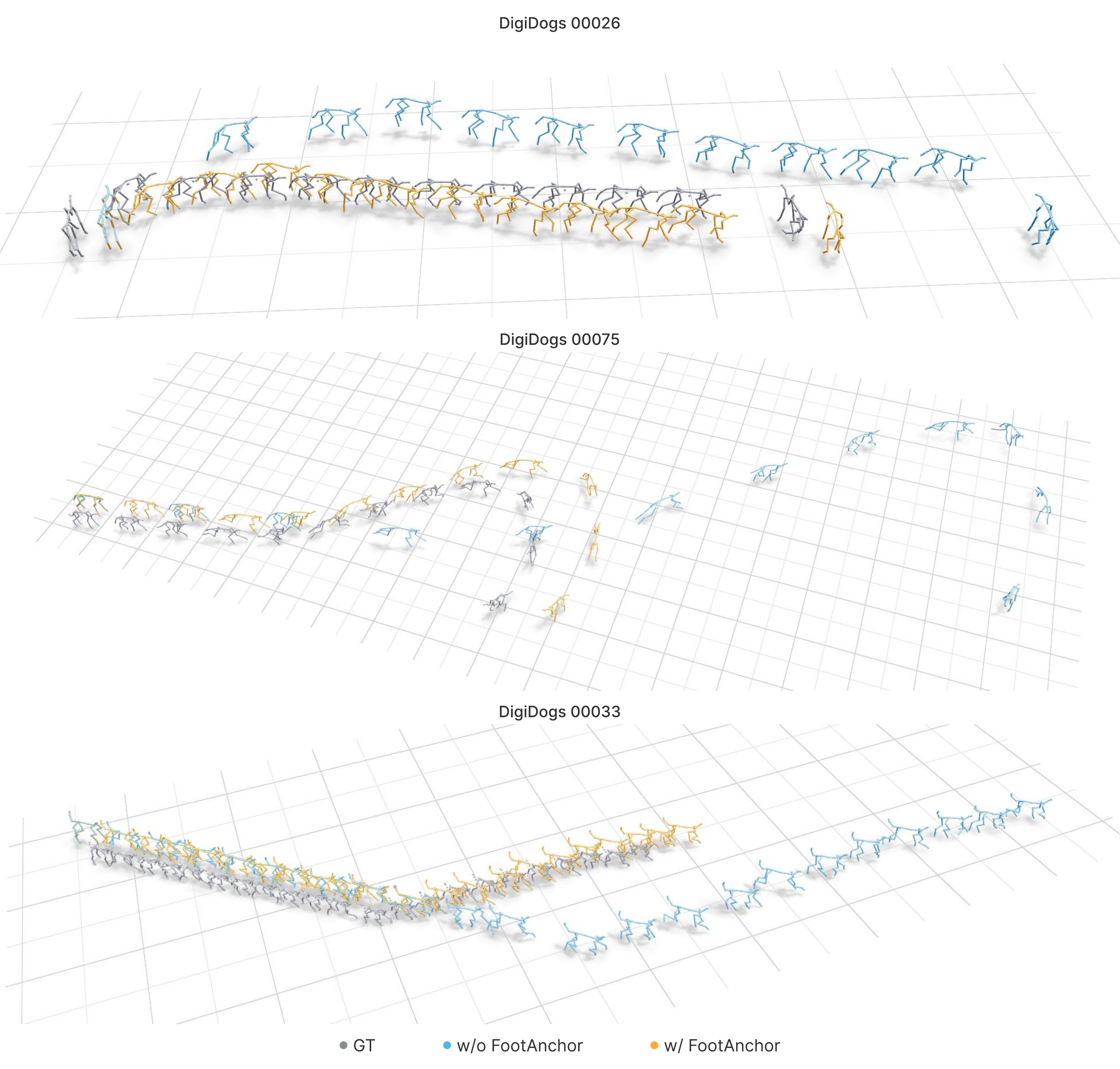}
\caption{Qualitative world-space dog trajectories on DigiDogs. Ground Truth (GT) is grey, ours with FootAnchor is in orange, and without is in blue.}
\label{fig:animal_qual_pose}
\end{figure*}

\begin{figure*}
\centering
\includegraphics[width=\textwidth]{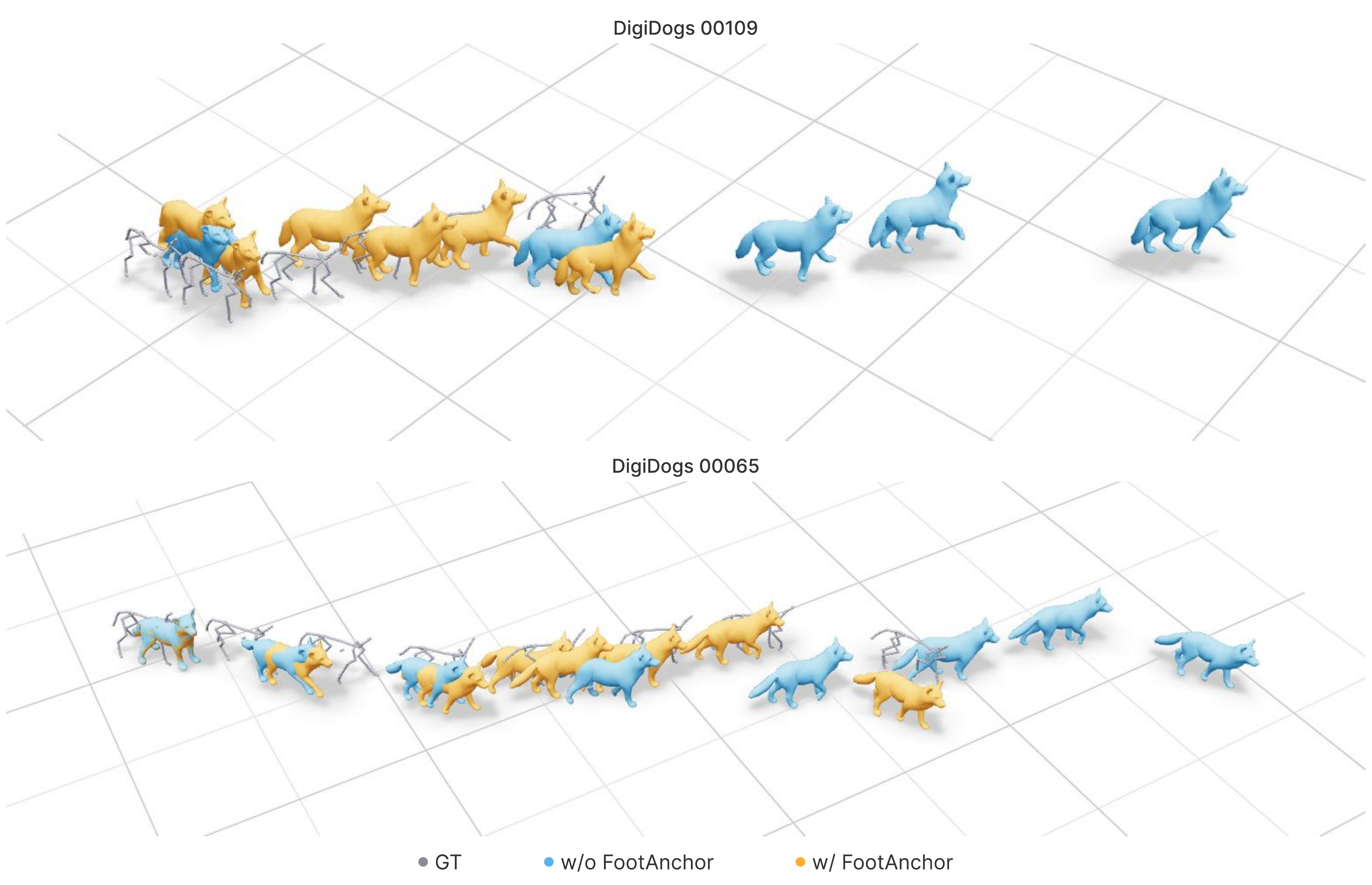}
\caption{Qualitative world-space dog mesh trajectories on DigiDogs. Ground Truth (GT) is grey, ours with FootAnchor is in orange, and without is in blue.}
\label{fig:animal_qual_mesh}
\end{figure*}

Figs.~\ref{fig:animal_qual_pose} and~\ref{fig:animal_qual_mesh} show sequences in which the dog walks along a curve or turns while the camera follows it. Without FootAnchor, the overestimated MoGe-2 scale stretches the camera trajectory, so the dog drifts away from the ground truth and overshoots after the turns. With FootAnchor, both the camera and the dog follow the ground-truth trajectories through the turns, with both predicted poses and PRIMA meshes. The remaining offsets mainly come from the depth error of the dog input, which is larger for meshes.

\section{Limitations}
\label{sec:limitations}
FootAnchor relies on the stance phase of gait, so its benefit depends on how
often the feet are planted. Running shortens stance and removes double
support~\cite{alexander1984gaits}, and sliding, shuffling or standing on moving
surfaces such as escalators violate the stationarity assumption. In these
cases, the acceptance checks are designed to reject the affected windows and
the scale state is held, so FootAnchor falls back to the depth-initialized
baseline rather than correcting it.

\end{document}